\documentclass[10pt,twocolumn,letterpaper]{article}

\usepackage{cvpr}

\newif\ifsupponly
\makeatletter
\newif\ifsupponly@discard
\AddToHook{shipout/before}{\ifsupponly@discard\DiscardShipoutBox\fi}
\long\def\supponly@write#1#2#3{\begingroup#2\let\@currentHref\@empty\let\protect\@unexpandable@protect
  \edef\reserved@a{\immediate\write#1{#3}}\reserved@a\endgroup\if@nobreak\ifvmode\nobreak\fi\fi}
\AtBeginDocument{\ifsupponly
  \supponly@discardtrue
  \let\supponly@protected@write\protected@write
  \let\protected@write\supponly@write
  \setcounter{tocdepth}{-2}%
\fi}
\newcommand\supponlyend{\ifsupponly
  \clearpage
  \supponly@discardfalse
  \let\protected@write\supponly@protected@write
  \setcounter{tocdepth}{3}%
\fi}
\makeatother

\usepackage{xspace}
\newcommand{\omnispeak}{OmniSpeak\xspace}

\usepackage{colortbl}

\usepackage{pifont}
\usepackage{algorithm}
\usepackage[noend]{algpseudocode}

\definecolor{cvprblue}{rgb}{0.21,0.49,0.74}
\usepackage[pagebackref,breaklinks,colorlinks,allcolors=cvprblue]{hyperref}
\usepackage{enumitem}
\usepackage[aboveskip=4pt]{caption}

\def\confName{CVPR}
\def\confYear{2027}

\title{OmniSpeak: Holistic Speaker Grounding of Who, Where, and When in the Wild}

\author{Zhongrui Gui$^{1}$ \quad Junyu Xie$^{1}$ \quad Tengda Han$^{1}$ \quad Weidi Xie$^{1,2}$ \quad Andrew Zisserman$^{1}$\\
$^{1}$Visual Geometry Group, University of Oxford\\
$^{2}$School of Artificial Intelligence (SAI), Shanghai Jiao Tong University\\
{\tt\small \{zhongrui,jyx,htd,weidi,az\}@robots.ox.ac.uk}
}

\begin{document}

\twocolumn[{%
\renewcommand\twocolumn[1][]{#1}%
\maketitle
\begin{center}
    \centering
    \captionsetup{type=figure}
    \includegraphics[width=\textwidth]{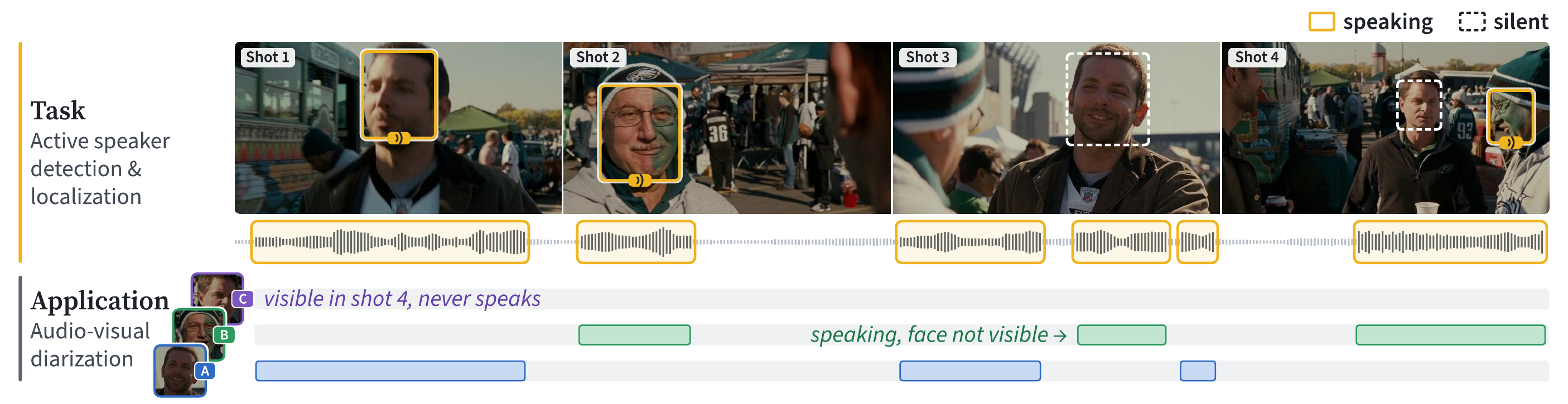}
    \caption{\textbf{Overview of audio-visual speaker perception.}
    Given full-frame video and synchronized audio, the goal is to identify who is speaking, where, and when. We propose a unified formulation of active speaker detection and localization, \emph{\omnispeak}, jointly predicting speaking activity and spatial locations of speakers without requiring pre-extracted face tracks. These spatially grounded predictions, in turn, enable downstream tasks such as audio-visual speaker diarization, associating speaking segments with speaker identities over time.}
    \label{fig:teaser}
    \vspace{4pt}
\end{center}%
}]

\begin{abstract}
Active speaker detection (ASD) determines speaking activity from pre-extracted face tracks, while active speaker localization (ASL) additionally locates speakers through a cascaded detection, tracking, and classification pipeline. We present \omnispeak, a unified framework that jointly localizes visible speakers and predicts their speaking activity directly from full-frame video. Building on the observation that audio-visual synchronization provides spatial cues for speaker localization, we pretrain dense synchronization across image regions. A query-based decoder then enables \textbf{end-to-end} speaker localization and speaking activity prediction. We further introduce MovieTalk, a 21.9-hour feature-film benchmark with frame-level annotations of on-screen speakers and off-screen speech. \omnispeak outperforms multi-stage pipelines on all six localization benchmarks. A single model trained across datasets also matches or outperforms dataset-specific specialists on six of seven ASD benchmarks. Finally, a simple diarization pipeline built on \omnispeak achieves the lowest or tied-lowest error on four of five audio-visual diarization benchmarks. Project page:
\url{https://www.robots.ox.ac.uk/~vgg/research/OmniSpeak/}

\end{abstract}

\section{Introduction}
\label{sec:intro}

When watching a conversation in a movie, we effortlessly know at every moment \textit{who is speaking, and where}, even when the speaker turns away or the voice comes from off screen. Active speaker detection (ASD) and active speaker localization (ASL) task a model to do the same speech assignment, using the video and audio streams.
ASD decides which of the given face tracks are speaking, whereas ASL spatially locates active speakers in the video frame.
ASD and ASL are the foundation for multiple downstream tasks, such as movie indexing~\citep{everingham2006hello, huh2024character}, video editing~\citep{leake2017computational, girmaji2025editiq}, assistive wearables~\citep{donley2021easycom, ryan2023egocentric}, and speaker diarization~\citep{chung2019said, xu2022ava}.

Current ASD methods perform well on curated benchmarks by improving temporal modeling, speaker interactions, and audio-visual fusion~\citep{tao2021someone, liao2023light, liao2025lr, wang2024loconet, wang2026gatefusion}. Most of them share one pipeline, in which an off-the-shelf face detector and tracker first cut face tracks from the video, and an audio-visual classifier then labels each track frame by frame -- so, the pipeline decides where to look {\em before} it listens. 
Because faces missed during detection or tracking never reach the classifier, no amount of downstream audio evidence can recover them.
Also, cropping discards the rest of the frame, including body posture and movement, and the spatial layout of the people -- information which matters most when faces are small, occluded or in profile.

However, {\em audio-visual synchronization already locates the speaker}. The speaking face is the image region whose motion follows the speech, so audio and video can be matched over the whole frame without first being told where the faces are~\citep{chung2016out, afouras2020self}.
We build on this observation with \emph{\omnispeak}, an 
{\em end-to-end} model that predicts the box and speaking activity of every visible person directly from full-frame video and audio. 
\omnispeak treats speaker perception as set prediction~\citep{carion2020end}: learnable queries attend to fused audio-visual representations and spatial visual features, and each query outputs a box, an existence score indicating face presence confidence within the predicted box, and a speaking score.
Because no crop is fixed in advance, detection errors no longer flow in from a separate stage, head and body movements stay available as cues alongside the lips, and the same architecture trains on full frames and on face crops of any resolution.
Fig.~\ref{fig:teaser} shows an example: every face in every frame gets a box and a speaking state, and linking these over time tells who speaks when.
Jointly predicting face boxes and speaking activity brings together two tasks that have traditionally been studied separately: ASD and ASL.

To train and evaluate the tasks more comprehensively, we curate the \emph{MovieTalk} dataset, a high-quality, 21.9-hour dataset from 277 feature films labeled frame by frame with face boxes and speaking activity. Its scenes are complex, with 38.6\% of the face boxes under 0.5\% of the frame and 37.3\% of the faces in profile. Per-frame speaker boxes also support audio-visual speaker diarization (AVD) through a simple pipeline that links detected faces into identities and matches them to the speakers of an audio diarizer.

In summary, our main contributions are threefold:
\begin{itemize}
    \item \textit{OmniSpeak, a unified end-to-end formulation and training paradigm:} We reformulate ASD and ASL as a single query-based set prediction over full video frames and audio, without prior external face detectors or trackers, and use synchronization pretraining that learns to reject silent listeners and off-screen speech (Sec.~\ref{sec:method}).
    \item \textit{The MovieTalk dataset:} We introduce \emph{MovieTalk}, 21.9 hours of feature films with frame-level labels for on-screen speakers and off-screen speech and a high proportion of small and profile faces (Sec.~\ref{sec:movietalk}).
    \item \textit{State-of-the-art generalist performance:} On face crops, a single \omnispeak model matches or outperforms every prior per-dataset specialist on six of seven ASD benchmarks, while on full frames with no prior detector, \omnispeak outperforms detector-based pipelines on all six ASL benchmarks and, combined with an audio diarizer using a simple pipeline, gives the lowest or tied-lowest diarization error on four of five AVD benchmarks (Sec.~\ref{sec:exp}).
\end{itemize}
\section{Related work}

\vspace{2pt}
\noindent\textbf{Active speaker detection and localization.}
Active speaker detection (ASD) identifies speaking individuals by combining audio and visual cues. Early works established large-scale benchmarks and explored audio-visual fusion~\citep{roth2020ava,alcazar2021maas,kopuklu2021design}, and subsequent approaches improved temporal modeling~\citep{tao2021someone,datta2022asd,liao2023light,liao2025lr}, cross-speaker interactions~\citep{alcazar2022end,min2022learning,wang2024loconet}, and cross-modal fusion~\citep{wang2026gatefusion}. However, most ASD methods rely on pre-extracted face tracks, and thus on external detection and tracking. Active speaker localization (ASL) also estimates where the speakers are, with recent methods for egocentric perception~\citep{jiang2022egocentric,yun2024spherical, huh2025advancing}, microphone arrays~\citep{berghi2023leveraging}, and full frames~\citep{qin2025robust}. In contrast, \omnispeak unifies detection and localization as set prediction from full-frame video and audio, and the same architecture also runs on face crops.

\vspace{2pt}
\noindent\textbf{Audio-visual synchronization and sound localization.}
Temporal synchronization provides fine-grained self-supervision, from lip synchronization~\citep{chung2016out} to contrastive alignment and multi-way matching~\citep{korbar2018cooperative,owens2018audio,chung2019perfect, kim2021look} and sparse temporal cues~\citep{iashin2022sparse,iashin2024synchformer}. Sound source localization instead asks where in the image a sound originates: \citet{arandjelovic2017look} learned audio-visual correspondence by distinguishing matching and mismatched pairs, later extended to localization~\citep{arandjelovic2018objects,senocak2018learning} and to dense grounding with fine-grained temporal alignment~\citep{hamilton2024separating,araujo2025cav,ryu2025seeing}. Closest to our work, \citet{afouras2020self} use synchronization to localize talking heads without object detectors and group them into audio-visual objects. However, reliable speaker correspondence remains challenging in unconstrained videos with off-screen speech and intermittent speaking activity. We therefore pretrain dense synchronization with silent listeners and off-screen speech as explicit negatives, and train a query-based detector on top of it.

\vspace{2pt}
\noindent\textbf{Audio-visual speaker diarization.}
Audio-visual speaker diarization determines who speaks when from acoustic and visual information, even with overlapping speech, background noise, and off-screen speakers. Early approaches associated speech segments with visible identities through audio-visual correspondence~\citep{chung2019said} or modeled speaker activity jointly~\citep{he2022end}. \citet{xu2022ava} introduced the AVA-AVD benchmark and AVR-Net, which combines audio and facial representations while accounting for missing visual information. Later approaches improved speaker discrimination through visual-guided embeddings~\citep{wuerkaixi2022dyvise}, cross-modal attention~\citep{yin2023afl}, late fusion of audio-only and visual-centric systems~\citep{pan2024late}, graph reasoning for egocentric video~\citep{min2023sthg}, and conversational and semantic context~\citep{huh2024character,cheng2025integrating,huang2026cinesrd}. Our framework complements these approaches by providing spatially localized speaking activity that can be integrated into existing audio-visual diarization pipelines.

\section{OmniSpeak}
\label{sec:method}

We introduce \omnispeak, a query-based detector that jointly processes video frames and synchronized audio to localize visible faces and predict their speaking activity at every frame. In this section, we first formulate active speaker detection and localization as a per-frame set prediction problem (Sec.~\ref{sec:formulation}). Then, we detail the \omnispeak architecture (Sec.~\ref{sec:detr}) and its training stages (Sec.~\ref{sec:sync_pretraining}). Finally, we extend \omnispeak to downstream audio-visual speaker diarization (Sec.~\ref{sec:diarization}).

\begin{figure*}[t]
    \centering
    \includegraphics[width=\textwidth]{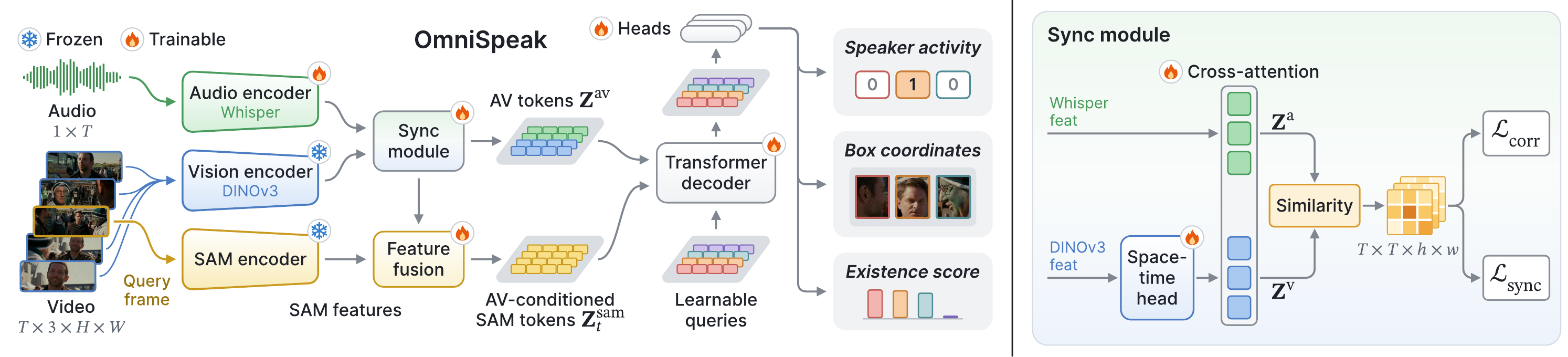}
    \caption{\textbf{Overview of \omnispeak.}
    \textit{Left:} Whisper~\citep{radford2023robust} audio features and DINOv3~\citep{simeoni2025dinov3} visual features provide audio-visual AV-tokens via the sync module. Feature fusion conditions the SAM features on the AV-tokens, and learnable queries in the transformer decoder cross-attend to both token streams. Three heads predict the speaking activity, box coordinates, and existence score of each face.
    \textit{Right:} In the sync module, a space-time transformer head refines the DINOv3 features and cross-attention fuses them with the Whisper features. Dense similarities between the audio and video tokens ($T \times T \times h \times w$) are max-pooled over space for the Stage~I losses $\mathcal{L}_{\mathrm{sync}}$ and $\mathcal{L}_{\mathrm{corr}}$.
    }
    \label{fig:architecture}
    \vspace{-12pt}
\end{figure*}

\subsection{Problem formulation}
\label{sec:formulation}
We introduce a unified formulation of active speaker detection (ASD) and active speaker localization (ASL) as a joint localization and classification task directly from synchronized audio $A$ and video frames $V = \{I_t\}_{t=1}^{T}$. At each timestamp $t$, the goal is to predict $\hat{\mathcal{Y}}_t = \{(\hat{\mathbf{b}}_{t,i}, \hat{y}_{t,i})\}_{i=1}^{N_t}$, 
where $\hat{\mathbf{b}}_{t,i} \in [0,1]^4$ and $\hat{y}_{t,i} \in [0,1]$ denote the normalized bounding box and speaking probability of each of the $N_t$ detected faces. For pre-cropped face inputs, this formulation naturally reduces to $N_t=1$ with $\hat{\mathbf{b}}_{t,1} = [0, 0, 1, 1]$. Such a setup is the standard regime assumed by conventional ASD methods, which follow a cascaded pipeline that first extracts face tracks $\mathcal{F} = \{F_i\}_{i=1}^{N}$ using external detectors and then predicts binary speaking labels for each isolated track. By operating directly on full frames, our formulation eliminates this dependency on external face detection and tracking, enabling spatial localization and audio-visual correspondence to be learned end-to-end.

\subsection{Query-based active speaker detector}
\label{sec:detr}

Because speaking is defined by how lip and facial motion align with speech over time, rather than static appearance, predictions require local temporal context. \omnispeak partitions the video into non-overlapping chunks of consecutive \textit{query frames}; for each query frame $I_t$ in a chunk, it predicts $\hat{\mathcal{Y}}_t$ conditioned on a shared context window of $T$ video frames $V$ and synchronized audio $A$.
As shown in Fig.~\ref{fig:architecture}~(Left), \omnispeak consists of two encoding streams ($\mathcal{E}_{\mathrm{av}}$, $\mathcal{E}_{\mathrm{sp}}$) and a query-based decoder ($\mathcal{D}$):
\begin{equation}
\begin{aligned}
\mathbf{Z}^{\mathrm{av}} &= \mathcal{E}_{\mathrm{av}}(A, V), \\
\mathbf{Z}^{\mathrm{sam}}_{t} &= \mathcal{E}_{\mathrm{sp}}(I_t, \mathbf{Z}^{\mathrm{av}}), \\
\hat{\mathcal{Y}}_t &= \mathcal{D}(\mathbf{Z}^{\mathrm{av}}, \mathbf{Z}^{\mathrm{sam}}_{t}).
\end{aligned}
\end{equation}
The audio-visual stream $\mathcal{E}_{\mathrm{av}}$ reads the clip, once for all query frames, and captures which image regions move with the speech, the spatial stream $\mathcal{E}_{\mathrm{sp}}$ reads each query frame and captures where the faces are, and the decoder $\mathcal{D}$ reads both to detect each face and its speaking activity.

\vspace{2pt}
\noindent\textbf{Audio-visual stream.}
We adopt Whisper~\citep{radford2023robust} to encode the audio $A$, and DINOv3~\citep{simeoni2025dinov3} to encode the clip $V \in \mathbb{R}^{T \times 3 \times H \times W}$ of frame height $H$ and width $W$. The synchronization module, shown in Fig.~\ref{fig:architecture}~(Right), first refines the visual features with self-attention layers in a space-time transformer head to enable motion awareness. The refined features are then cross-attended with audio features, yielding $T$ audio tokens $\mathbf{Z}^{\mathrm{a}}$ and $T \times h \times w$ visual tokens $\mathbf{Z}^{\mathrm{v}}$, respectively. Their concatenation gives the audio-visual (AV) tokens
$\mathbf{Z}^{\mathrm{av}}$ that carry synchronization cues.

\vspace{2pt}
\noindent\textbf{Spatial stream.}
A SAM3~\citep{carion2026sam} encoder maps each query frame $I_t$ to a high-resolution feature map. Replacing SAM3's manual prompt encoder, our feature fusion module uses $\mathbf{Z}^{\mathrm{av}}$ as implicit audio-visual prompts: it refines the spatial map via self-attention and attends to $\mathbf{Z}^{\mathrm{av}}$ via cross-attention, producing AV-conditioned tokens $\mathbf{Z}^{\mathrm{sam}}_{t}$ that supply spatially precise localization cues.

\vspace{2pt}
\noindent\textbf{Query-based decoder.}
Following DETR~\citep{carion2020end}, the transformer decoder $\mathcal{D}$ holds a fixed set of learnable queries for each query frame, and each query represents one face. Every decoder layer applies self-attention among the queries, so that faces in the same frame inform each other, and then cross-attention to the AV tokens $\mathbf{Z}^{\mathrm{av}}$ of the clip and to the AV-conditioned SAM tokens $\mathbf{Z}^{\mathrm{sam}}_{t}$ of the query frame. Three heads read each final query $i$ and predict a speaking score $\hat{y}_{t,i}$, a box $\hat{\mathbf{b}}_{t,i}$, and an existence score $\hat{e}_{t,i}$ for whether the query holds a visible face. Separating existence from speaking keeps localization stable for silent faces as well as speakers. The queries with high existence scores form the final detection outputs $\hat{\mathcal{Y}}_t$.

\vspace{2pt}
\noindent\textbf{Propagation.}
The detections of different frames carry no identity. To associate identities across time, we use the off-the-shelf SAM3~\citep{carion2026sam} propagator to link the detected faces across frames into face tracks.

\subsection{Training formulation}
\label{sec:sync_pretraining}

\omnispeak learns both fine-grained audio-visual synchronization and accurate spatial localization, which require different levels of supervision: synchronization can be learned directly from paired audio and video, whereas localization requires explicit bounding-box and speaking-activity supervision. We therefore adopt a two-stage training paradigm: Stage~I pretrains the synchronization module using only raw audio-visual pairs without box annotations, and Stage~II trains the full \omnispeak model in an end-to-end manner.

\vspace{2pt}
\noindent\textbf{Stage I: Synchronization pretraining.}
Stage I pretrains the synchronization module with the Whisper and DINOv3 encoders frozen as in Fig.~\ref{fig:architecture}~(Right). Let $\mathbf{Z}^{\mathrm{a}}_{n}$ and $\mathbf{Z}^{\mathrm{v}}_{t,s}$ denote the $\ell_2$-normalized tokens at audio step $n$ and spatial location $s \in \Omega$ of frame $t$, for $n, t \in \{1, \dots, T\}$. Following~\citet{afouras2020self}, we compute their inner-product similarities and max-pool over space to obtain a temporal synchronization matrix $S \in \mathbb{R}^{T \times T}$:
\begin{equation}
S_{n,t} = \alpha \max_{s \in \Omega} \left\langle \mathbf{Z}^{\mathrm{a}}_{n}, \mathbf{Z}^{\mathrm{v}}_{t,s} \right\rangle + \beta,
\end{equation}
where $\alpha, \beta \in \mathbb{R}$ are learnable affine parameters. Taking the spatial maximum ensures that the score is determined by the region best synchronized with the audio, enabling synchronization pretraining without bounding-box annotations.

Prior works train $S$ using a contrastive objective alone~\citep{chung2016out, chung2019perfect, afouras2020self}. However, synchronization is only defined when the audio matches a visible speaking face; for silent listeners or off-screen speech, a contrastive loss still forces a relative winner. We therefore train with both positive pairs ($y=1$, containing a visible active speaker) and negative pairs ($y=0$, containing silent faces or mismatched speech; see the Appendix for construction details), optimizing the Stage~I objective:
\begin{equation}
\mathcal{L}_{\mathrm{stageI}} = \mathcal{L}_{\mathrm{corr}} + y\,\mathcal{L}_{\mathrm{sync}} + (1-y)\lambda_{\mathrm{null}}\mathcal{L}_{\mathrm{null}}.
\end{equation}
Here, $y \in \{0, 1\}$ supervises global audio-visual correspondence and acts as a gate between positive and negative supervision on $S$:
\begin{itemize}[leftmargin=*, nosep]
    \item \textbf{Correspondence loss ($\mathcal{L}_{\mathrm{corr}}$):} A lightweight CNN head reads $S$ to predict a clip-level correspondence logit $c$, trained on all pairs via $\mathcal{L}_{\mathrm{corr}} = \mathrm{BCE}(c, y)$.
    \item \textbf{Synchronization loss ($\mathcal{L}_{\mathrm{sync}}$):} Active only on positive pairs ($y=1$) over valid speech timestamps $n \in \mathcal{Q}$, where $\mathcal{Q} \subseteq \{1, \dots, T\}$ denotes the timestamps at which active speech is present and the visual motion can be unambiguously aligned to the audio (excluding silent pauses where synchronization cannot be observed). It combines a bidirectional InfoNCE loss $\mathcal{L}_{\mathrm{InfoNCE}}$ that ranks diagonal (aligned) entries $S_{n,n}$ above off-diagonal entries, and a BCE loss $\mathcal{L}_{\mathrm{match}}$ that pulls aligned entries $S_{n,n}$ to $1$.
    \item \textbf{Null loss ($\mathcal{L}_{\mathrm{null}}$):} Active only on negative pairs ($y=0$), this BCE loss pushes all entries of $S$ towards $0$ so that non-synchronized pairs yield low absolute scores.
\end{itemize}
Full formulations and implementation details are provided in the Appendix.

\vspace{2pt}
\noindent\textbf{Stage II: Joint ASD training.}
After pretraining the synchronization module, we train the whole model jointly, as shown in Fig.~\ref{fig:architecture}~(Left). The audio-visual stream, including the Whisper audio encoder, is tuned from the Stage~I weights, while the DINOv3 and SAM3 image encoders stay frozen. In each frame, each query predicts a face existence score, a bounding box, and a speaking score. During training, Hungarian matching assigns queries to ground-truth faces using only standard object detection costs, i.e., face existence classification via BCE and bounding-box regression via $\ell_1$ and generalized IoU (GIoU), while excluding the speaking score. Thus, assignment depends solely on spatial localization rather than speaking state, preventing a poorly localized box with a correct speaking prediction from replacing an accurate box. The Stage~II loss reads
\begin{equation}
\begin{aligned}
\mathcal{L}_{\mathrm{stageII}}
={}& \lambda_{\mathrm{e}}\mathcal{L}_{\mathrm{exist}}
+\lambda_{\mathrm{\ell_1}}\mathcal{L}_{\mathrm{\ell_1}}
+\lambda_{\mathrm{GIoU}}\mathcal{L}_{\mathrm{GIoU}} \\
&+\lambda_{\mathrm{asd}}\mathcal{L}_{\mathrm{asd}}
+\lambda_{\mathrm{point}}\mathcal{L}_{\mathrm{point}}.
\end{aligned}
\end{equation}
Here, $\mathcal{L}_{\mathrm{exist}}$ classifies whether each query is matched to a face (down-weighted for unmatched queries), $\mathcal{L}_{\mathrm{\ell_1}}$ and $\mathcal{L}_{\mathrm{GIoU}}$ regress the boxes of matched queries, and $\mathcal{L}_{\mathrm{asd}}$ uses a BCE loss to classify the speaking state of matched faces with speaking labels. 
Finally, $\mathcal{L}_{\mathrm{point}}$ acts as a spatial anchor to prevent the audio-visual synchronization learned in Stage~I from drifting during Stage~II fine-tuning. At each active-speech frame $t$, it applies a spatial softmax to the similarity map $\langle \mathbf{Z}^{\mathrm{a}}_{t}, \mathbf{Z}^{\mathrm{v}}_{t,s} \rangle$ and maximizes the log-probability mass inside ground-truth speaking face boxes, keeping high similarity concentrated on the active speakers.

All terms are averaged over queries and frames, with supervision also applied to the outputs of intermediate decoder layers (see the Appendix).

\subsection{Audio-visual speaker diarization}
\label{sec:diarization}

\omnispeak predicts \textit{who is speaking and where} at each frame, whereas audio-visual diarization requires temporal speech segments $(t_{\mathrm{start}}, t_{\mathrm{end}}, k)$ with consistent speaker identity $k \in \mathcal{K}$ across the recording (including off-screen speakers).
We obtain these diarization segments via a three-step pipeline on the per-frame predictions $\hat{\mathcal{Y}}_t$ (Sec.~\ref{sec:formulation}):
\begin{enumerate}[label=(\roman*), wide=0pt, labelsep=0.25em, itemsep=2pt, topsep=3pt]
    \item \textbf{Visual identity clustering.} We extract face embeddings and average them over each track. These track embeddings are then clustered into a set of visual identities $\mathcal{V}$, where each identity $v \in \mathcal{V}$ has visual speech intervals $\mathcal{S}^{\mathrm{vis}}_v$ formed from the speaking frames of its constituent tracks.
    \item \textbf{Audio diarization and cross-modal matching.} To capture off-screen speech, we run an off-the-shelf speaker diarization model over the full recording to obtain a set of audio clusters $\mathcal{A}$, where each cluster $a \in \mathcal{A}$ has audio speech intervals $\mathcal{S}^{\mathrm{aud}}_a$. Each audio cluster $a$ is matched to the visual identity $v \in \mathcal{V}$ whose intervals $\mathcal{S}^{\mathrm{vis}}_v$ share the greatest temporal overlap with $\mathcal{S}^{\mathrm{aud}}_a$, or left unmatched if this overlap falls below a threshold.
    \item \textbf{Segment merging.} The final speaker set $\mathcal{K}$ comprises matched pairs $(v, a)$, unmatched visual identities $v'$, and unmatched audio identities $a_{\mathrm{off\text{-}screen}}$. For each matched pair $(v, a)$, we merge $\mathcal{S}^{\mathrm{vis}}_v$ and $\mathcal{S}^{\mathrm{aud}}_a$ either by taking their temporal union or by prioritizing visual predictions when the face is visible, whereas unmatched $v'$ and $a_{\mathrm{off\text{-}screen}}$ retain their respective visual and audio speech intervals.
\end{enumerate}
The Appendix provides the full pipeline.
\section{The MovieTalk dataset}
\label{sec:movietalk}

\begin{figure}
    \centering
    \includegraphics[width=\linewidth]{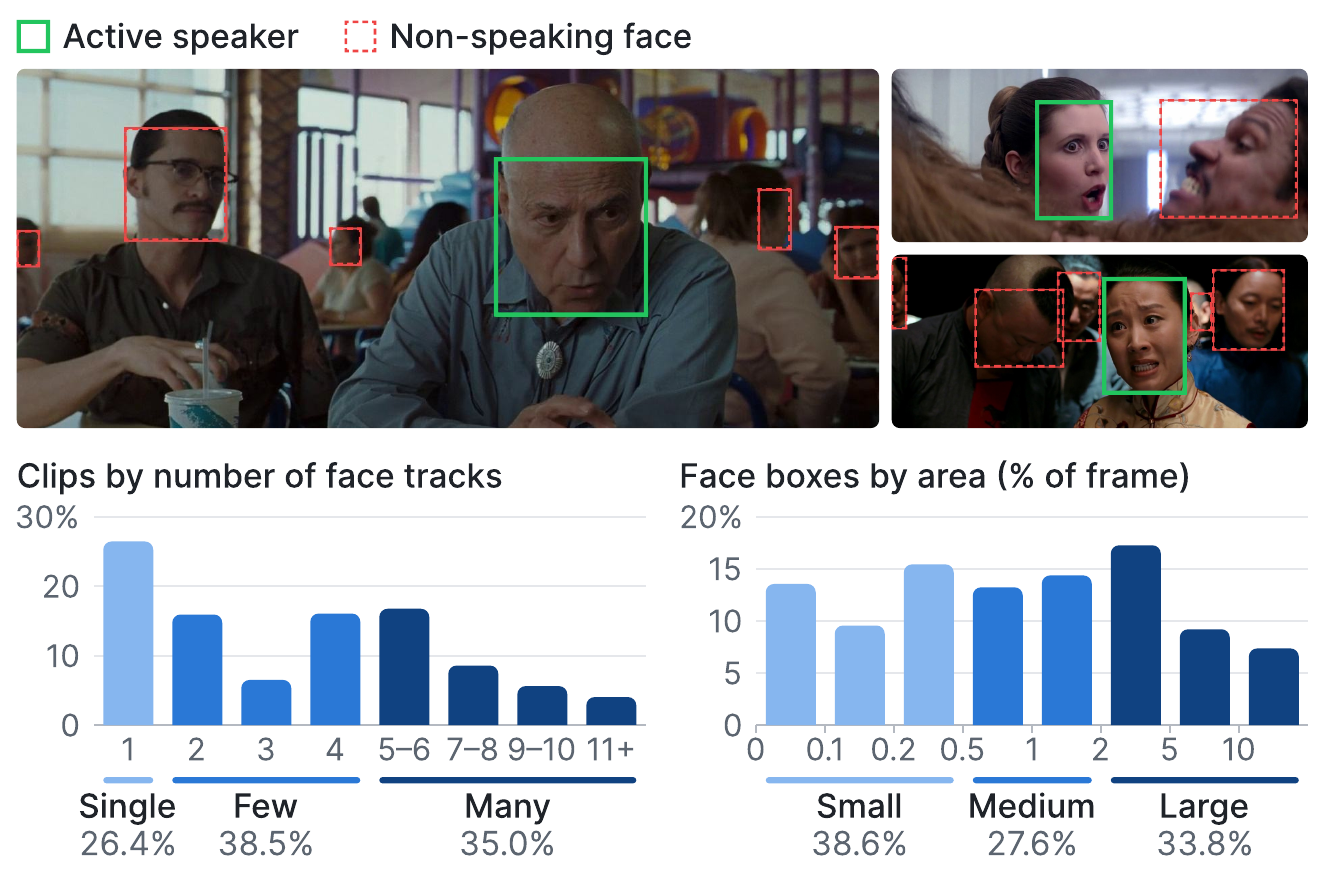}
    \caption{\textbf{Visualization and statistics of MovieTalk.}
    \textit{Top:} Representative frames showcasing diverse scene complexities, head poses, and face scales (green: speaking; red: non-speaking).
    \textit{Bottom:} Distributions of face tracks per clip (single, few, many) and relative face sizes (small, medium, large).
    }
    \vspace{-12pt}
    \label{fig:dataset_vis}
\end{figure}

In this section, we introduce \emph{MovieTalk}, a large-scale benchmark designed for both model training and evaluation in \textit{active speaker detection (ASD)} and \textit{active speaker localization (ASL)}. Curated from 277 feature films, the dataset encompasses 21.9 hours of high-definition video across 12,067 clips, with 5.9M densely annotated face bounding boxes across 53,642 continuous face tracks (Tab.~\ref{tab:dataset_stats}).
For each frame, we annotate all visible faces with bounding boxes and binary speaking labels, supporting both ASD and ASL. Speaking and non-speaking faces are shown in green and red, respectively, in Fig.~\ref{fig:dataset_vis}. An additional frame-level binary label indicates the presence of off-screen speech, without assigning a bounding box. Unlike existing benchmarks such as AVA-ActiveSpeaker~\citep{roth2020ava}, UniTalk~\citep{nguyen2025revisiting}, and WASD~\citep{roxo2024wasd}, which restrict annotations to visible faces, MovieTalk provides dense, frame-level annotations for both on-screen faces and off-screen speech. We split MovieTalk by movie to ensure no overlap between training and evaluation: 208 movies (9,659 clips, 17.52 hours) are used for training, 23 movies (604 clips, 1.10 hours) for validation, and 46 movies (1,804 clips, 3.27 hours) for testing.

\vspace{2pt}
\noindent\textbf{Dataset statistics.}
Off-screen speech accounts for 23.6\% of speaking activity (12.2\% of video duration) and is labelled frame by frame.
In contrast, among prior benchmarks, only Talkies~\citep{alcazar2021maas} annotates it, with a single video-level label for each 1.5\,s clip. MovieTalk also features challenging head poses, with 37.3\% of faces in profile view (45.2\% in the test split). Moreover, 38.6\% of face boxes occupy less than 0.5\% of the frame, compared with 6.6\% in AVA-ActiveSpeaker and 5.1\% in WASD. The median face area is only 0.9\%, versus 5.1\% and 2.1\% in AVA-ActiveSpeaker and WASD, respectively.

\vspace{2pt}
\noindent\textbf{Curation pipeline.} 
We construct MovieTalk via a semi-automated annotation pipeline. First, we apply WhisperX~\citep{bain2023whisperx} to transcribe the audio streams and extract candidate clips containing speech. We then use SAM3~\citep{carion2026sam} to extract continuous face tracks across the selected segments. Finally, human annotators manually label the frame-level speaking activity for each track while filtering out clips with inferior tracking quality, ensuring high-fidelity annotations across the dataset. To guarantee a gold-standard evaluation benchmark, the test split undergoes an additional round of independent double-annotation to verify label consistency.

\begin{table}[t]
  \centering
  \small
  \setlength{\tabcolsep}{3pt}
  \newcommand{\cmark}{\ding{51}}
  \newcommand{\xmark}{\ding{55}}
  \begin{tabular}{l ccccc}
    \toprule
            &     Off-       &          & Face   & Face  & Faces / \\
    Dataset & screen & Duration & Tracks & Crops & Frame   \\
    \midrule
    AVA~\citep{roth2020ava}              & \xmark & 37.9\,h & 37.7K           & 3.44M & 1.46 \\
    UniTalk~\citep{nguyen2025revisiting} & \xmark & 20.4\,h & 48.7K           & 4.00M & 2.61 \\
    WASD~\citep{roxo2024wasd}            & \xmark & 29.1\,h & \phantom{0}9.6K & 7.40M & 2.58 \\
    \rowcolor{cvprblue!8}
    \textbf{MovieTalk}                   & \cmark & 21.9\,h & 53.6K           & 5.89M & 3.20 \\
    \bottomrule
  \end{tabular}
\caption{\textbf{Dataset statistics.}
    MovieTalk is comparable in size to previous ASD datasets while giving more comprehensive annotations: it has the most face tracks and the most faces per frame, and, unlike the others, it also labels off-screen speech.}
    \vspace{-12pt}
  \label{tab:dataset_stats}
\end{table}
\section{Experiments}
\label{sec:exp}

We evaluate \omnispeak on three tasks, which are \textit{active speaker detection (ASD)}, \textit{active speaker localization (ASL)}, and \textit{audio-visual speaker diarization (AVD)}.

\subsection{Experimental setup}
\label{sec:exp_setup}

\begin{table*}[t]
  \centering
  \small
  \newcommand{\best}[1]{\textbf{#1}}
  \newcommand{\second}[1]{\underline{#1}}
  \newcommand{\na}{--}
  \newcommand{\group}[1]{\multicolumn{10}{l}{\textit{#1}} \\[1pt]}
  \newcommand{\cmark}{\ding{51}}
  \newcommand{\xmark}{\ding{55}}
  \newcommand{\ours}{\rowcolor{cvprblue!8}}
  \setlength{\tabcolsep}{9pt}
  
  \begin{tabular}{l c cc c c c c c c}
    \toprule
    & & \multicolumn{2}{c}{AVA$^\dagger$}
    & WASD & UniTalk & MovieTalk
    & Talkies & Columbia & Ego4D \\
    \cmidrule(lr){3-4}
    \cmidrule(lr){5-5}
    \cmidrule(lr){6-6}
    \cmidrule(lr){7-7}
    \cmidrule(lr){8-8}
    \cmidrule(lr){9-9}
    \cmidrule(l){10-10}
    Method & No GT box & mAP & AUC & mAP & mAP & mAP
           & mAP & F1 & mAP \\
    \midrule

    \group{Specialist Setting (Per-Dataset Training)}

    TalkNet~\citep{tao2021someone}
      & \xmark & 93.1 & 96.8 & 92.3 & 75.7 & 89.6
      & 94.4 & 96.2 & 51.7 \\

    Light-ASD~\citep{liao2023light}
      & \xmark & 95.0 & 97.7 & 93.7 & \na & 90.0
      & 96.2 & 95.5 & 52.8 \\

    LR-ASD~\citep{liao2025lr}
      & \xmark & 95.4 & 97.9 & \na & \na & 86.6
      & 96.5 & \second{96.4} & \na \\

    LoCoNet$^*$~\citep{wang2024loconet}
      & \xmark & \second{96.1} & \second{98.2}
      & \na & 82.2 & \second{93.3}
      & \second{97.2} & 68.1$^\ddagger$
      & 68.4 \\

    GateFusion~\citep{wang2026gatefusion}
      & \xmark & \na & \na & \second{96.1}
      & \second{86.1} & \na
      & \na & \na & \best{77.8} \\

    \ours \textbf{OmniSpeak$_{\mathrm{face}}$}
      & \xmark & \best{96.2} & \best{98.2}
      & \best{98.0} & \best{90.0} & \best{94.1}
      & \best{98.2} & \best{96.6}
      & \second{75.7} \\

    \midrule
    \group{Generalist Setting (Unified Multi-Dataset Training)}

    \ours \textbf{OmniSpeak$_{\mathrm{face}}$}
      & \xmark & \best{96.1} & \best{98.2}
      & \best{97.4} & \best{90.1}
      & \best{93.3}
      & \best{97.9} & \best{97.3}
      & \second{77.7} \\

    \ours \textbf{OmniSpeak$_{\mathrm{full}}$}
      & \cmark & 95.3 & \second{97.9}
      & \best{97.0} & \second{84.9} & \best{93.8}
      & 94.7$^\ddagger$
      & \best{97.3}$^\ddagger$
      & 61.8$^\ddagger$ \\

    \bottomrule
  \end{tabular}

  \caption{\textbf{Comparison with state-of-the-art ASD methods.}
  A single OmniSpeak$_{\mathrm{face}}$ generalist matches or outperforms the prior per-dataset specialists on six of seven benchmarks, and OmniSpeak$_{\mathrm{full}}$ outperforms them on three without ground-truth face boxes as input (No GT box).
  Our specialists train on \emph{the same data} as the baselines, ensuring an apples-to-apples comparison.
  \best{Best} and \second{second-best}, with each of our rows ranked against the prior methods only.
  \na{}: unavailable.
  $^*$Full frames at evaluation.
  $^\dagger$Non-dubbed videos.
  $^\ddagger$Zero-shot.
  }
  \vspace{-8pt}
  \label{tab:asd_exp}
\end{table*}

\vspace{2pt}
\noindent\textbf{Evaluation settings.} We evaluate ASD in two settings. In the \textit{specialist setting}, we train a separate model on each benchmark with the same training split as prior work. In the \textit{generalist setting}, we train one model on a mixture of datasets and evaluate it on all benchmarks. We report two generalist models with the same architecture in Tab.~\ref{tab:asd_exp}: one takes face crops (\textit{\omnispeak{}$_{\mathrm{face}}$}), and the other takes full frames with no external face detector or tracker (\textit{\omnispeak{}$_{\mathrm{full}}$}). For both ASL and AVD, we use the generalist model to jointly predict face bounding boxes and speaking activity directly from full-frame videos.
 
\vspace{2pt}
\noindent\textbf{Datasets.}
For ASD, we evaluate \omnispeak on six standard benchmarks, AVA-ActiveSpeaker~\cite{roth2020ava}, WASD~\cite{roxo2024wasd}, UniTalk~\cite{nguyen2025revisiting}, Talkies~\cite{alcazar2021maas}, Columbia~\cite{chakravarty2016cross}, and Ego4D-ASD~\cite{Grauman_2022_CVPR}, and on our new MovieTalk dataset. For ASL, we evaluate on AVA-ActiveSpeaker, WASD, UniTalk, Ego4D-ASD, MovieTalk, and EasyCom~\cite{donley2021easycom}.
For AVD, we evaluate on five benchmarks: AVA-AVD~\cite{xu2022ava}, MSDWild~\cite{liu2022msdwild}, Ego4D-AVD~\cite{Grauman_2022_CVPR}, LLR-TV~\cite{korbar2024look}, and Bazinga!-gold-TV~\cite{lerner2022bazinga}. The Appendix describes them.

\vspace{2pt}
\noindent\textbf{Baselines.}
We compare against five representative \emph{ASD} baselines: TalkNet~\citep{tao2021someone}, Light-ASD~\citep{liao2023light}, LR-ASD~\citep{liao2025lr}, LoCoNet~\citep{wang2024loconet}, and GateFusion~\citep{wang2026gatefusion}. These methods employ different audio-visual fusion and temporal modeling strategies, providing a comprehensive comparison across the evaluated benchmarks.
For \emph{ASL}, we compare against the aforementioned ASD baselines combined with SAM3~\citep{carion2026sam} face tracks to generate speaker bounding boxes. We additionally compare against state-of-the-art egocentric ASL methods, including MAVASL~\cite{jiang2022egocentric}, MuST~\cite{yun2024spherical}, and EgoAdapt~\cite{chowdhury2025egoadapt}, on EasyCom (see full results in the Appendix).
For \emph{AVD}, we compare against audio-only and audio-visual methods. The audio-only baselines are pyannote~\citep{bredin2023pyannote,plaquet2023powerset}, SimpleDiar~\citep{huh2023simplediar}, and DiariZen~\citep{han2025leveraging}. The audio-visual baselines are AVR-Net~\citep{xu2022ava}, AFL-Net~\citep{yin2023afl}, and CineSRD~\citep{huang2026cinesrd} on AVA-AVD, MSDWild~AV~\citep{liu2022msdwild} on MSDWild, SPELL~\citep{min2022learning} and STHG~\citep{min2023sthg} on Ego4D-AVD, and LLR~\citep{korbar2024look} and CAVSC~\citep{huh2024character} on LLR-TV and Bazinga!-gold-TV.

\vspace{2pt}
\noindent\textbf{Evaluation metrics.} Following the standard protocol of each benchmark for ASD, we report mean Average Precision (mAP) on AVA-ActiveSpeaker, WASD, UniTalk, MovieTalk, Talkies, and Ego4D, computed from frame-level speaking scores of the annotated faces. On AVA-ActiveSpeaker, we additionally report the area under the ROC curve (AUC). On Columbia, we follow prior work and report the F1 score averaged over its five speakers.

For ASL, we report speaking-face $\text{AP}{@IoU=50}$ using the standard Hungarian matching. Positive predictions matched to active speakers are true positives, unmatched predictions are false positives, and missed active speakers are false negatives (unmatched non-speaking faces are ignored). Because datasets adopt divergent box conventions (\eg, tight face crops in UniTalk \vs looser head boxes in WASD), a fixed IoU penalizes systematic framing shifts rather than localization fidelity. We therefore calibrate predicted boxes via a linear transform $(c_x + \delta_x w,\, c_y + \delta_y h,\, s_w w,\, s_h h)$ that maximizes matched IoU. This transform is fitted on the exact same held-out training subset per dataset across our method and all baselines to ensure fairness; no calibration is applied to EasyCom for our method.

For AVD, we report the diarization error rate (DER), the duration of missed speech, false alarms, and speaker confusion as a fraction of the total speech time. We use a 0.25\,s collar on AVA-AVD, MSDWild, LLR-TV, and Bazinga!-gold-TV: AVA-AVD follows the AVR-Net protocol with oracle speech activity, while the latter three score overlapped speech (averaged over test shows for LLR-TV and Bazinga!-gold-TV). On Ego4D-AVD, we use the official scorer with no collar and average DER over clips.

\vspace{2pt}
\noindent\textbf{Implementation details.}
For synchronization pretraining, we use LRS2~\citep{chung2017lip}, Seamless-Interaction~\citep{agrawal2025seamless}, AVSpeech~\citep{ephrat2018looking}, FineVideo~\citep{Farré2024FineVideo}, and the MovieTalk training split. We then train the full-frame generalist on multi-resolution frames from AVA-ActiveSpeaker, MovieTalk, UniTalk, and WASD, and the face-crop generalist on fixed-resolution crops from these four datasets plus Talkies, TalkSet~\citep{tao2021someone}, and Ego4D.
In Stage~I, each clip forms one negative pair: a random or same-speaker mismatch (retaining the positive pair) or, half as often, a listener-only or silent-listener mismatch (replacing it). We augment via $\pm 0.4$\,s audio shifts and, on 25\% of non-MovieTalk clips, distractor speech with mild audio-visual perturbations; Stage~II adds distractor speech on 30\% of clips. The 6-layer decoder uses 200 queries per frame. We train with Adam (Stage~I) and AdamW (Stage~II) at learning rate $10^{-4}$ for Stage~I and frozen-backbone Stage~II, lowering to $2\times 10^{-5}$ when fine-tuning the audio-visual stream. At inference, videos are resampled to 25\,fps and split into non-overlapping 16-frame query chunks, each centered in a $T{=}64$-frame context window. The audio-visual stream encodes each 64-frame window once per chunk, while the spatial stream and decoder evaluate each query frame once; face crops run identically without a separate mode. For AVD, we use DiariZen's WavLM-Large~\citep{han2025leveraging} audio branch and tune hyperparameters on each benchmark's validation split following prior work. Full details appear in the Appendix.

\begin{figure}
    \centering
    \includegraphics[width=\linewidth]{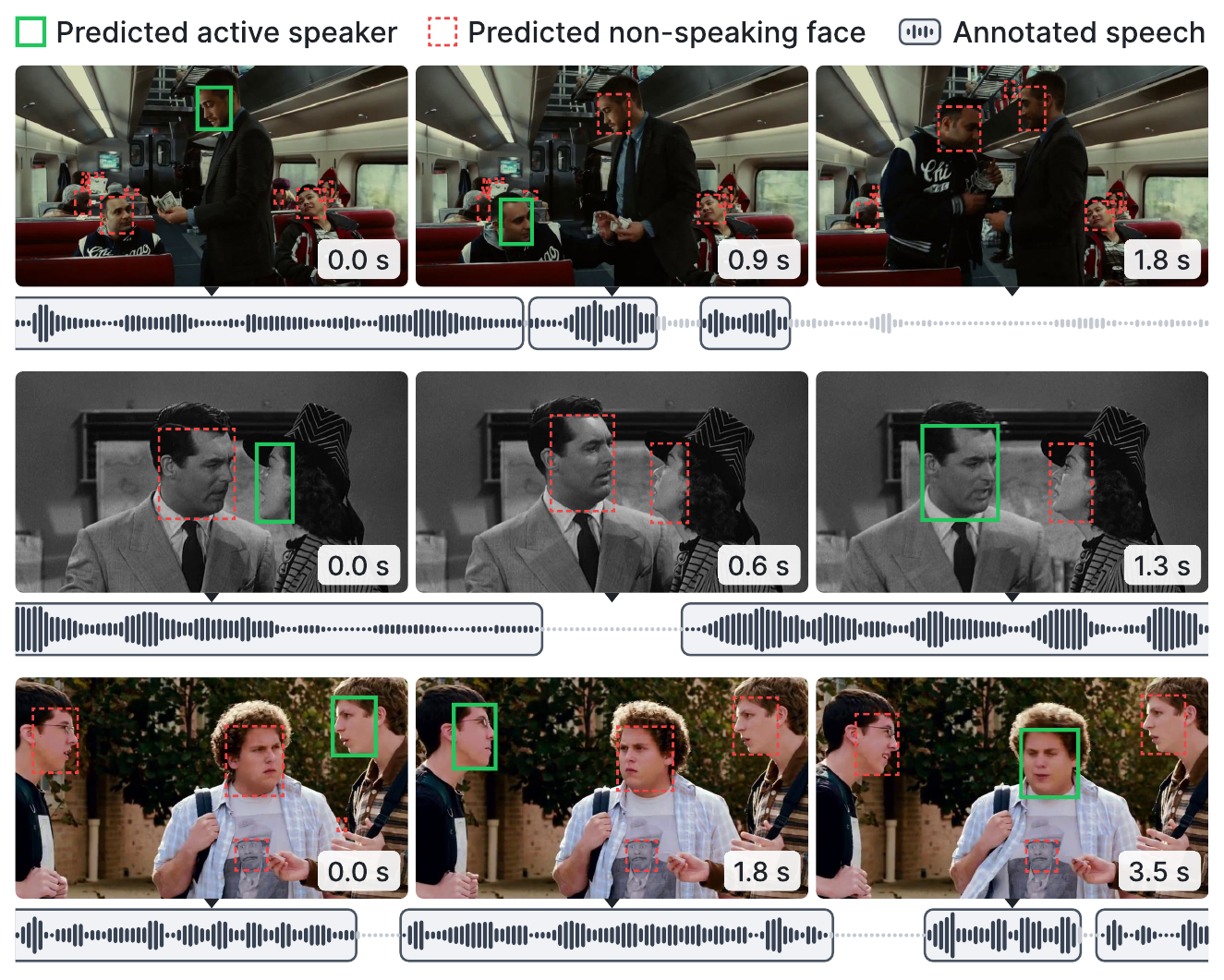}
    \vspace{-16pt}
    \caption{\textbf{Qualitative results of \omnispeak.}
    The model detects the faces in three frames from each of three movie clips and predicts their speaking states.
    The waveform beneath each row is the clip's audio, with the annotated speech segments outlined and a marker where each frame falls.
    }
    \label{fig:qualitative}
\end{figure}

\subsection{Active speaker detection results}

We evaluate our method against state-of-the-art ASD methods under both the \textit{specialist} and \textit{generalist} settings. For AVA-ActiveSpeaker, we report results on the non-dubbed subset, as dubbed speech breaks alignment with visible articulation and makes synchronization-based detection ill-posed; full results are in the Appendix.

\vspace{2pt}
\noindent\textbf{Results.}
In the specialist setting, OmniSpeak$_{\mathrm{face}}$ leads on six of seven benchmarks (Tab.~\ref{tab:asd_exp}), achieving 90.0\% and 98.0\% mAP on UniTalk (+3.9) and WASD (+1.9). It also outperforms prior methods on Talkies (+1.0), MovieTalk (+0.8), Columbia (+0.2), and AVA (+0.1), matching LoCoNet's 98.2\% AUC using only the query face rather than all faces in the frame. GateFusion leads on Ego4D by 2.1 points, largely due to limited dataset-specific training data and SAM tracking drift under severe egocentric motion, a gap that vanishes in the generalist setting.

In the generalist setting, a single OmniSpeak$_{\mathrm{face}}$ model trained on unified data stays within 0.8 points of per-dataset specialists on AVA, WASD, MovieTalk, and Talkies, while surpassing them on UniTalk, Columbia, and Ego4D (+2.0). Against prior methods, it ties LoCoNet on AVA and MovieTalk, ties GateFusion on Ego4D, and outperforms baselines on WASD, UniTalk (+4.0), Talkies, and Columbia.

Operating on full frames without ground-truth face boxes or external tracking, OmniSpeak$_{\mathrm{full}}$ still beats prior crop-based methods on WASD (97.0\% mAP, +0.9), MovieTalk (93.8\%, +0.5), and zero-shot Columbia (97.3\% F1). Notably, MovieTalk is the only benchmark where full frames outperform face crops (+0.5), underscoring the value of broader scene context. Even without privileged box inputs, it remains competitive on UniTalk (84.9\% mAP, 1.2 behind GateFusion) and generalizes to unseen Talkies (94.7\%) and egocentric Ego4D (61.8\%).

\subsection{Active speaker localization results}

\begin{table}[t]
    \centering
    \small
    \newcommand{\na}{--}
    \newcommand{\group}[1]{\multicolumn{7}{l}{\textit{#1}} \\[1pt]}
    \newcommand{\ours}{\rowcolor{cvprblue!8}}
    \setlength{\tabcolsep}{2.6pt}

    \resizebox{\columnwidth}{!}{%
    \begin{tabular}{l cccccc}
      \toprule
      Method & AVA & WASD & UniTalk & MovieTalk & Ego4D & EasyCom \\
      \midrule
      \group{Specialist Setting (Per-Dataset Training)}
      TalkNet~\citep{tao2021someone}     & 80.9 & 75.2                   & 67.1                               & 78.3             & 37.0 & 69.1\rlap{$^\dagger$} \\
      Light-ASD~\citep{liao2023light}   & 81.2 & \underline{77.2}       & 70.6\rlap{$^\dagger$}              & 79.1             & 44.6\rlap{$^\dagger$} & 71.6 \\
      LR-ASD~\citep{liao2025lr}      & 82.9 & 74.9\rlap{$^\dagger$}  & \underline{73.5}\rlap{$^\dagger$}  & 75.6             & \underline{45.8}\rlap{$^\dagger$} & \na \\
      LoCoNet~\citep{wang2024loconet}     & \underline{84.3} & 75.7\rlap{$^\dagger$}  & 71.3                      & \underline{83.5} & 43.2\rlap{$^\dagger$} & 71.8 \\
      MuST~\citep{yun2024spherical}        & \na & \na & \na & \na & \na & \underline{73.5} \\
      \midrule
      \group{Generalist Setting (Unified Multi-Dataset Training)}
      \ours \textbf{OmniSpeak$_{\mathrm{full}}$}  & \textbf{84.7} & \textbf{86.9}         & \textbf{80.0}          & \textbf{86.7}         & \textbf{53.3}\rlap{$^\ddagger$} & \textbf{76.4}\rlap{$^\ddagger$} \\
      \bottomrule
    \end{tabular}%
    }
    \caption{\textbf{Active speaker localization mAP@IoU=0.5.}
      Baselines use SAM3 face tracks; OmniSpeak$_{\mathrm{full}}$ uses its own detections on full frames.
      For methods without per-dataset weights, we evaluate all available checkpoints and report the best.
      EasyCom: In-FoV mAP with single-channel audio, baselines as published (full comparison in the Appendix).
      \textbf{Best} and \underline{second-best}.
      $^\dagger$AVA-trained checkpoint.
      $^\ddagger$Zero-shot.}
    \label{tab:localization}
  \end{table}

We benchmark OmniSpeak$_{\mathrm{full}}$ in the \textit{generalist setting} directly against competing baselines evaluated with their specialized, per-dataset weights. For all baseline methods (except on EasyCom, where we report numbers directly from prior work), we extract face tracks with SAM3~\citep{carion2026sam}, the model our spatial stream builds on; results with S3FD~\citep{zhang2017s}, the detector used during their training, are given in the Appendix. In contrast, OmniSpeak$_{\mathrm{full}}$ is entirely end-to-end, directly predicting face boxes without relying on external face detection or tracking. Additionally, we evaluate our method on EasyCom~\citep{donley2021easycom}, the standard benchmark for egocentric audio-visual localization.

\vspace{2pt}
\noindent\textbf{Results.}
Jointly predicting boxes and speaking activity outperforms detector-based pipelines on all five benchmarks (Tab.~\ref{tab:localization}), even with a single model evaluated against per-dataset baselines. Margins are largest on WASD (86.9\% vs.\ 77.2\% mAP), unseen Ego4D (53.3\% vs.\ 45.8\%), and UniTalk (80.0\% vs.\ 73.5\%), and smaller on fine-tuned MovieTalk (+3.2) and AVA (+0.4).
A face that the tracker misses never reaches the classifier of a baseline, whereas our queries attend to the whole frame. Fig.~\ref{fig:qualitative} shows such predictions on three movie clips, where the speaking state follows the speaker turns.

Our model establishes the state of the art on EasyCom using only a single audio channel. Without EasyCom fine-tuning or any egocentric training, it achieves 76.4\% In-FoV mAP (Tab.~\ref{tab:localization}), outperforming MuST, the strongest single-channel baseline trained on EasyCom, by 2.9 points. After fine-tuning, it sets a new state of the art at 91.0\% mAP, surpassing multi-channel MuST (89.9\%) by 1.1 points (see the Appendix). Unlike multi-channel approaches, our model relies solely on audio-visual synchronization rather than spatial audio cues for speaker localization.

\subsection{Audio-visual speaker diarization results}

\begin{table}[t]
  \centering
  \footnotesize
  \newcommand{\best}[1]{\textbf{#1}}
  \newcommand{\second}[1]{\underline{#1}}
  \newcommand{\na}{--}
  \newcommand{\group}[1]{\multicolumn{7}{l}{\textit{#1}} \\[1pt]}
  \newcommand{\ours}{\rowcolor{cvprblue!8}}
  \setlength{\tabcolsep}{1.5pt}

  \resizebox{\columnwidth}{!}{%
  \begin{tabular}{l c cc c c c}
    \toprule
    & AVA-AVD$^\dagger$
    & \multicolumn{2}{c}{MSDWild}
    & Ego4D
    & LLR-TV
    & Bazinga! \\
    \cmidrule(lr){2-2}
    \cmidrule(lr){3-4}
    \cmidrule(lr){5-5}
    \cmidrule(lr){6-6}
    \cmidrule(l){7-7}
    Method & DER$\downarrow$
      & few$\downarrow$ & many$\downarrow$ & val$\downarrow$ & mean$\downarrow$ & mean$\downarrow$ \\
    \midrule

    \group{Audio-only}
    pyannote$^\S$~\citep{bredin2023pyannote}
      & 34.3$^\ddagger$
      & 14.6 & 31.7 & 53.2 & 30.4$^\|$ & 57.0$^\|$ \\
    SimpleDiar~\citep{huh2023simplediar}
      & \na
      & \na & \na & \na & 24.4 & 53.9 \\
    DiariZen$^\S$~\citep{han2025leveraging}
      & 30.2$^\ddagger$
      & \second{7.3} & \second{24.7} & \best{48.2} & \second{19.3} & \second{49.5} \\

    \midrule
    \group{Audio-visual}
    AVR-Net~\citep{xu2022ava}
      & 20.6
      & \na & \na & \na & \na & \na \\
    AFL-Net~\citep{yin2023afl}
      & 19.7
      & \na & \na & \na & \na & \na \\
    CineSRD~\citep{huang2026cinesrd}
      & \best{19.0}
      & \na & \na & \na & \na & \na \\
    MSDWild AV~\citep{liu2022msdwild}
      & \na
      & 12.2 & 25.9 & \na & \na & \na \\
    SPELL~\citep{min2022learning}
      & \na
      & \na & \na & 66.6 & \na & \na \\
    STHG~\citep{min2023sthg}
      & \na
      & \na & \na & 59.4 & \na & \na \\
    LLR$^\P$~\citep{korbar2024look}
      & \na
      & \na & \na & \na & 27.0 & 71.3 \\
    CAVSC~\citep{huh2024character}
      & \na
      & \na & \na & \na & 23.1 & 57.4 \\

    \midrule
    \ours \textbf{OmniSpeak$_{\mathrm{full}}$}
      & \best{19.0}
      & \best{6.5} & \best{20.6} & \second{48.3} & \best{18.4} & \best{45.3} \\

    \bottomrule
  \end{tabular}
  }

  \caption{\textbf{Comparison with state-of-the-art diarization methods.}
  DER (\%, lower is better).
  $^\dagger$Oracle speech activity.
  $^\ddagger$Own speech detection; not ranked.
  $^\S$Run by us, with pyannote 3.1.
  $^\|$Reported by CAVSC.
  $^\P$Reproduced by CAVSC with corrected labels.
  }
  \vspace{-4pt}
  \label{tab:avd_main}
\end{table}

\begin{table}[t]
  \centering
  \small
  \newcommand{\best}[1]{\textbf{#1}}
  \newcommand{\second}[1]{\underline{#1}}
  \newcommand{\tie}[1]{{\scriptsize(#1)}}
  \newcommand{\cmark}{\ding{51}}
  \newcommand{\xmark}{\ding{55}}
  \newcommand{\na}{--}
  \newcommand{\ours}{\rowcolor{cvprblue!8}}
  \setlength{\tabcolsep}{3.2pt}

  \resizebox{\columnwidth}{!}{%
  \begin{tabular}{l c cccc r}
    \toprule
    Method & No GT box & mAP & P & R & F1 & Cost \\
    \midrule
    Gemini 4 Argon~\citep{google2026gemini4argon} & \xmark & 78.7 \tie{66.5} & 71.3 & 64.4 & 67.6 & \$8.6 \\
    Gemini 4 Carbon~\citep{google2026gemini4carbon} & \xmark & 81.1 \tie{69.3} & 75.5 & 65.1 & 69.9 & \$12.8 \\
    GPT-6.3 Astra~\citep{openai2026gpt63astra} & \xmark & \best{91.5} \tie{89.6} & \best{83.5} & \best{87.4} & \best{85.4} & \$14.3 \\
    \midrule
    \ours \textbf{OmniSpeak$_{\mathrm{full}}$} & \cmark & \second{86.6} \tie{86.2} & \second{82.9} & \second{76.3} & \second{79.5} & \na \\
    \bottomrule
  \end{tabular}%
  }

  \caption{\textbf{Comparison with MLLMs on the MovieTalk test subset on active speaker detection.}
  The MLLMs receive the ground-truth face boxes drawn on every frame.
  mAP orders tied scores in the method's favor; in brackets, mAP with ties evaluated as one group.
  Precision (P), recall (R) and F1 at probability 0.5.
  \emph{Cost: API cost per minute of input video.}
  }
  \vspace{-4pt}
  \label{tab:mllm}
\end{table}

We combine the full-frame generalist model with an audio diarizer through the pipeline of Sec.~\ref{sec:diarization}.

\begin{table}[t]
  \centering
  \small
  \newcommand{\na}{--}
  \newcommand{\ours}{\rowcolor{cvprblue!8}}
  \setlength{\tabcolsep}{5pt}
  \begin{tabular}{l ccc}
    \toprule
    Method & Tracking & ASD & End-to-end \\
    \midrule
    S3FD + LoCoNet~\citep{wang2024loconet}        & 26.6 & 281 & 24.3 \\
    SAM3 + LoCoNet~\citep{wang2024loconet}        & 2.23 & 350 & 2.22 \\
    \quad + compiled SAM3                          & 3.03 & 350 & 3.00 \\
    \midrule
    \ours \textbf{OmniSpeak$_{\mathrm{full}}$}    & \na  & \na & 9.51 \\
    \ours \quad + compiled SAM3 trunk               & \na  & \na & 10.55 \\
    \bottomrule
  \end{tabular}
  \caption{\textbf{Inference speed (fps).}
    Measured on a single B200 GPU across six AVA validation clips (2,961 frames at 25\,fps).
    Cascaded baselines track faces before running LoCoNet, whereas OmniSpeak$_{\mathrm{full}}$ runs in a single pass on full frames.
    Compiled OmniSpeak$_{\mathrm{full}}$ uses TF32 and cuDNN autotune.}
    \vspace{-12pt}
  \label{tab:inference_time}
\end{table}

\vspace{2pt}
\noindent\textbf{Results.}
Our pipeline achieves the best or tied-best DER on four of the five benchmarks in Tab.~\ref{tab:avd_main}. On AVA-AVD with oracle speech, our DER of 19.0\% ties CineSRD~\citep{huang2026cinesrd}. On MSDWild, it reaches 6.5\% on few.val and 20.6\% on many.val; since audio-only DiariZen~\citep{han2025leveraging} is both the strongest baseline there and our off-the-shelf speaker diarization model, the reductions of 0.8 and 4.1 percentage points over DiariZen directly measure what the visual predictions add. On Ego4D-AVD, our 48.3\% is 11.1 points below STHG~\citep{min2023sthg}, the best audio-visual baseline, and 0.1 points above DiariZen alone, as the camera wearer speaks without ever appearing on screen and faces therefore have less to add. Finally, on LLR-TV and Bazinga!-gold-TV, our pipeline reaches 18.4\% and 45.3\%, which are 0.9 and 4.2 points below DiariZen and 4.7 and 12.1 points below \citet{huh2024character}, the best audio-visual baseline, ranking best on all three LLR-TV shows and on six of the nine Bazinga!-gold-TV shows as detailed in the Appendix.

\subsection{Ablation study}
\label{sec:supp_ablation}
We first compare \omnispeak with multimodal LLMs and analyze its inference speed, and then ablate unified training data, synchronization pretraining, the pretraining objective, and detection versus joint prediction.

\vspace{2pt}
\noindent\textbf{Evaluation with proprietary models.}
We evaluate our full-frame generalist against Gemini~4 Argon~\citep{google2026gemini4argon}, Gemini~4 Carbon~\citep{google2026gemini4carbon}, and GPT-6.3 Astra~\citep{openai2026gpt63astra} on 100 MovieTalk test clips (Tab.~\ref{tab:mllm}); Opus~5.5~\citep{anthropic2026opus55} is excluded as it lacks audio inputs. All three receive ground-truth face boxes on every frame, whereas \omnispeak detects faces itself. GPT-6.3 Astra performs best, with 91.5\% mAP and 85.4\% F1, at an API cost of \$203.87 for 14.3 minutes of video. \omnispeak reaches 86.6\% mAP and 79.5\% F1, ahead of the stronger Gemini model (Carbon) at 81.1\% and 69.9\%. Moreover, Gemini outputs coarse probabilities that cause widespread score ties; evaluating ties together drops Carbon to 69.3\% mAP versus 86.2\% for \omnispeak (protocol in the Appendix).

\vspace{2pt}
\noindent\textbf{Analysis of inference speed.}
Tab.~\ref{tab:inference_time} compares OmniSpeak$_{\mathrm{full}}$ with detector-based cascades. Tracking is the bottleneck: LoCoNet runs at 281--350\,fps alone, yet the full cascade drops to 24.3\,fps with S3FD tracks and 2.22\,fps with the SAM3 tracks in Tab.~\ref{tab:localization}. OmniSpeak$_{\mathrm{full}}$ jointly predicts boxes and speaking activity at 9.51\,fps (4.3$\times$ faster than SAM3+LoCoNet), or 10.55 vs.\ 3.00\,fps with compiled SAM3. While S3FD+LoCoNet is faster, our method easily beats it on all ASL benchmarks (see the Appendix).

\begin{table*}[t]
  \centering
  \small
  \newcommand{\best}[1]{\textbf{#1}}
  \newcommand{\second}[1]{\underline{#1}}
  \newcommand{\na}{--}
  \newcommand{\ours}{\rowcolor{cvprblue!8}}
  \setlength{\tabcolsep}{7pt}

  \begin{tabular}{l c cc c c c c c c}
    \toprule
    & & \multicolumn{2}{c}{AVA$^\dagger$}
    & WASD & UniTalk & MovieTalk
    & Talkies & Columbia & Ego4D \\
    \cmidrule(lr){3-4}
    \cmidrule(lr){5-5}
    \cmidrule(lr){6-6}
    \cmidrule(lr){7-7}
    \cmidrule(lr){8-8}
    \cmidrule(lr){9-9}
    \cmidrule(l){10-10}
    Method & Crops & mAP & AUC & mAP & mAP & mAP
           & mAP & F1 & mAP \\
    \midrule

    TalkNet~\citep{tao2021someone}
      & A & 86.3 & 93.2 & 88.8 & 80.4 & 85.3 & 92.0 & 95.6 & 47.9 \\
      & B & 88.4 & 94.5 & 89.3 & 80.4 & 85.3 & 92.1 & 95.4 & 49.0 \\
      & C & 91.0 & 95.4 & 91.0 & 81.1 & 86.7 & 93.5 & 96.2 & 56.4 \\
    \midrule

    Light-ASD~\citep{liao2023light}
      & A & 85.4 & 93.2 & 90.5 & 77.9 & 81.8 & 91.0 & 96.7 & 51.1 \\
      & B & 86.4 & 93.7 & 90.7 & 77.9 & 81.8 & 91.0 & 96.7 & 49.2 \\
      & C & 87.1 & 93.7 & 90.4 & 77.7 & 83.4 & 90.0 & 94.3 & 45.8 \\
    \midrule

    LR-ASD~\citep{liao2025lr}
      & A & 86.0 & 93.3 & 90.6 & 79.6 & 83.1 & 92.5 & 96.7 & 50.2 \\
      & B & 87.3 & 93.9 & 91.2 & 79.6 & 83.1 & 92.6 & 96.9 & 48.6 \\
      & C & 88.5 & 94.2 & 92.3 & 80.3 & 82.9 & 92.1 & 97.0 & 48.8 \\
    \midrule

    LoCoNet$^*$~\citep{wang2024loconet}
      & A & 92.3 & 96.3 & 94.2 & 85.3 & 91.9 & 95.9 & 97.0 & 54.4 \\
      & B & \second{93.5} & \second{97.0} & \second{94.8} & 85.3 & 91.9 & 95.9 & 96.9 & 57.3 \\
      & C & 92.9 & 96.7 & 94.7 & \second{85.8} & \second{92.1} & \second{96.2} & \second{97.3} & \second{61.9} \\
    \midrule

    \ours \textbf{OmniSpeak$_{\mathrm{face}}$}
      & \na & \best{96.1} & \best{98.2}
      & \best{97.4} & \best{90.1} & \best{93.3}
      & \best{97.9} & \best{97.3}
      & \best{77.7} \\

    \bottomrule
  \end{tabular}

  \caption{\textbf{Cross-dataset generalization of baselines after calibrating face-crop scales.}
  Prior methods need per-dataset weights because face-box scales vary across benchmarks. Even when trained on our unified multi-dataset mixture with face boxes calibrated to the SAM3 scale, crop-based baselines still struggle to generalize across datasets and fall behind our \textbf{OmniSpeak}$_{\mathrm{face}}$ generalist.
  \textbf{A}: trained on crops of SAM3-scale boxes and evaluated on crops of each benchmark's native box.
  \textbf{B}: the same checkpoints as A, with test boxes calibrated to the SAM3 scale before cropping (identical to A on UniTalk and MovieTalk, which already use SAM3 boxes).
  \textbf{C}: retrained and evaluated using wider $224{\times}224$ crops around the SAM3-scale box.
  \best{Best} and \second{second-best}.
  $^*$Full frames at evaluation.
  $^\dagger$Non-dubbed videos. 
  }
  \label{tab:supp_crop_scale}
\end{table*}

\vspace{2pt}
\noindent\textbf{Baselines trained on the same unified data.}\label{sec:supp_same_data}
To test whether unified training data alone explains our cross-dataset gains, we retrain TalkNet, Light-ASD, LR-ASD, and LoCoNet on our unified face-crop training set and evaluate them on the same face tracks as OmniSpeak$_{\mathrm{face}}$ (\cref{tab:supp_crop_scale}). Because benchmarks annotate face boxes at different scales, we evaluate the retrained baselines under three crop settings:
\begin{itemize}[leftmargin=*, itemsep=2pt, topsep=2pt]
    \item \textit{Setting A:} trained on tight crops of the SAM3-scale face box (resized to 112 pixels) and tested on tight crops of each benchmark's native box, which introduces a scale mismatch at test time.
    \item \textit{Setting B:} the same checkpoints as Setting~A, with each test box mapped to the SAM3 scale before cropping to remove that scale mismatch.
    \item \textit{Setting C:} retrained and evaluated on wider $224{\times}224$ demo-style crops centered on the SAM3-scale box to preserve surrounding facial context.
\end{itemize}

\vspace{2pt}
\noindent\textit{Results.}
The results show that cross-dataset generalization stems from the model architecture rather than the unified training data alone. Even after calibrating test boxes to the SAM3 scale (Settings~B and~C), every retrained baseline drops on AVA by 2.1 to 7.9 points compared to its per-dataset checkpoint in \cref{tab:asd_exp}. By contrast, OmniSpeak$_{\mathrm{face}}$ stays within 0.1 points of its AVA specialist and ranks first on all eight metrics in every setting. Compared to LoCoNet, the strongest retrained baseline, OmniSpeak$_{\mathrm{face}}$ leads by up to 4.3 points across all the third-person benchmarks and by 15.8 points on Ego4D, holding up much better under egocentric camera motion, off-angle faces, and diverse scenes.

\begin{table*}[t]
  \centering
  \small
  \newcommand{\best}[1]{\textbf{#1}}
  \newcommand{\ours}{\rowcolor{cvprblue!8}}
  \newcommand{\lossrow}{\rowcolor{gray!10}}
  \newcommand{\loss}[1]{\textcolor{red!80!black}{\textminus#1}}
  \setlength{\tabcolsep}{7pt}

  \begin{tabular}{l cc c c c c c c}
    \toprule
    & \multicolumn{2}{c}{AVA$^\dagger$}
    & WASD & UniTalk & MovieTalk
    & Talkies & Columbia & Ego4D \\
    \cmidrule(lr){2-3}
    \cmidrule(lr){4-4}
    \cmidrule(lr){5-5}
    \cmidrule(lr){6-6}
    \cmidrule(lr){7-7}
    \cmidrule(lr){8-8}
    \cmidrule(l){9-9}
    Pretraining & mAP & AUC & mAP & mAP & mAP
                & mAP & F1 & mAP \\
    \midrule
    \ours \textbf{Ours}
      & \best{94.8} & \best{97.5}
      & \best{95.5} & \best{87.4} & \best{91.9}
      & \best{96.6} & \best{96.8}
      & \best{67.1} \\
    None
      & 93.4 & 96.9 & 94.9 & 83.6 & 90.1 & 94.0 & 90.2 & 64.9 \\
    \midrule
    \lossrow Loss
      & \loss{1.4} & \loss{0.6} & \loss{0.6} & \loss{3.8} & \loss{1.8} & \loss{2.5} & \loss{6.6} & \loss{2.2} \\
    \bottomrule
  \end{tabular}

  \caption{\textbf{Ablation on no synchronization pretraining.}
  Removing synchronization pretraining hurts performance on every metric, showing that direct ASD supervision cannot replace the representations learned during Stage~I.
  \best{Best} in bold.
  Loss: None minus Ours, computed before rounding.
  $^\dagger$Non-dubbed videos.}
  \label{tab:supp_abl_nosync_frozen}
\end{table*}

\vspace{2pt}
\noindent\textbf{Direct supervised training.}\label{sec:supp_abl_direct}
To measure what synchronization pretraining adds, we train the face-crop model, OmniSpeak$_{\mathrm{face}}$, with direct supervision alone and compare it to our pretrained model at the end of Stage~II's frozen phase (\cref{tab:supp_abl_nosync_frozen}).

Both pretraining ablations (this one and InfoNCE-only pretraining below) follow this protocol. As detailed in Appendix~\ref{sec:supp_impl}, generalist Stage~II training has two phases (with DINOv3 and the SAM3 image encoder frozen throughout): a \textit{frozen phase} keeping the Stage~I audio-visual stream fixed while training the feature fusion, decoder, and prediction heads to align them with the pretrained features, and a \textit{fine-tuning phase} that unfreezes the audio-visual stream. Evaluating right after the frozen phase isolates the pretrained representations before fine-tuning modifies them; all models run on face crops as detailed in Appendix~\ref{sec:supp_impl}.

Without synchronization pretraining, we randomly initialize the synchronization module (Sec.~\ref{sec:detr}) while loading the same Whisper, DINOv3, and SAM3 weights as OmniSpeak$_{\mathrm{face}}$. Rather than holding the synchronization module frozen during this phase, we train it from the first update under $\mathcal{L}_{\mathrm{stageII}}$, enabling $\mathcal{L}_{\mathrm{point}}$ from the start to steer its heatmap toward speaking faces using box supervision. The synchronization module uses the frozen-phase learning rate of $10^{-4}$ (without the $0.25$ multiplier applied to a pretrained audio-visual stream during fine-tuning), while Whisper stays frozen as in pretraining. Both models stop after this phase under the same data, update budget, and settings as Appendix~\ref{sec:supp_impl}.

\vspace{2pt}
\noindent\textit{Results.}
Without synchronization pretraining, performance drops on all eight metrics (\cref{tab:supp_abl_nosync_frozen}), even though the baseline trains its audio-visual stream during this phase whereas ours stays frozen. The drop is largest on Columbia (6.6 F1 points) and UniTalk (3.8 mAP points), followed by Talkies (2.5), Ego4D (2.2), MovieTalk (1.8), and AVA (1.4), and smallest on WASD mAP and AVA AUC (0.6 points each). Under the same training data and update budget, box-level ASD labels alone still cannot match what Stage~I learns from raw audio-visual pairs.

\begin{table*}[t]
  \centering
  \small
  \newcommand{\best}[1]{\textbf{#1}}
  \newcommand{\ours}{\rowcolor{cvprblue!8}}
  \newcommand{\lossrow}{\rowcolor{gray!10}}
  \newcommand{\loss}[1]{\textcolor{red!80!black}{\textminus#1}}
  \setlength{\tabcolsep}{7pt}

  \begin{tabular}{l cc c c c c c c}
    \toprule
    & \multicolumn{2}{c}{AVA$^\dagger$}
    & WASD & UniTalk & MovieTalk
    & Talkies & Columbia & Ego4D \\
    \cmidrule(lr){2-3}
    \cmidrule(lr){4-4}
    \cmidrule(lr){5-5}
    \cmidrule(lr){6-6}
    \cmidrule(lr){7-7}
    \cmidrule(lr){8-8}
    \cmidrule(l){9-9}
    Pretraining & mAP & AUC & mAP & mAP & mAP
                & mAP & F1 & mAP \\
        \midrule
    \ours \textbf{Ours}
      & \best{94.8} & \best{97.5}
      & \best{95.5} & \best{87.4} & \best{91.9}
      & \best{96.6} & \best{96.8}
      & \best{67.1} \\
    InfoNCE only
      & 93.6 & 96.8 & 95.1 & 86.9 & 90.6 & 96.0 & 96.6 & 62.5 \\
    \midrule
    \lossrow Loss
      & \loss{1.2} & \loss{0.7} & \loss{0.4} & \loss{0.5} & \loss{1.3} & \loss{0.5} & \loss{0.2} & \loss{4.7} \\
    \bottomrule
  \end{tabular}

  \caption{\textbf{Ablation on InfoNCE-only pretraining.}
  Replacing Stage~I pretraining with InfoNCE alone lowers performance on every metric, showing that standard contrastive objectives fall short without correspondence classification and negative-pair modeling.
  \best{Best}.
  Loss: InfoNCE only minus Ours, computed before rounding.
  $^\dagger$Non-dubbed videos.}
  \label{tab:supp_abl_infonce_frozen}
\end{table*}

\begin{table*}[t]
  \centering
  \small
  \newcommand{\best}[1]{\textbf{#1}}
  \newcommand{\ours}{\rowcolor{cvprblue!8}}
  \newcommand{\lossrow}{\rowcolor{gray!10}}
  \newcommand{\loss}[1]{\textcolor{red!80!black}{\textminus#1}}
  \setlength{\tabcolsep}{4.5pt}

  \begin{tabular}{l ccc ccc cccc}
    \toprule
    & \multicolumn{3}{c}{MovieTalk}
    & \multicolumn{3}{c}{Ego4D}
    & \multicolumn{4}{c}{Listener} \\
    \cmidrule(lr){2-4}
    \cmidrule(lr){5-7}
    \cmidrule(l){8-11}
    Pretraining & Listener & Off-screen & No speech
                & Listener & Off-screen & No speech
                & AVA & WASD & UniTalk & Talkies \\
    \midrule
    \ours \textbf{Ours}
      & \best{96.1} & \best{96.4} & \best{98.1}
      & \best{76.4} & \best{77.8} & \best{91.2}
      & \best{95.5} & \best{97.4} & \best{95.3} & \best{98.5} \\
    InfoNCE only
      & 95.5 & 95.8 & 97.7
      & 71.8 & 74.0 & 89.8
      & 95.1 & 97.2 & 95.2 & 98.2 \\
    \midrule
    \lossrow Loss
      & \loss{0.7} & \loss{0.7} & \loss{0.3}
      & \loss{4.6} & \loss{3.9} & \loss{1.4}
      & \loss{0.4} & \loss{0.2} & \loss{0.1} & \loss{0.3} \\
    \bottomrule
  \end{tabular}

  \caption{\textbf{Separation of silent listeners and off-screen speech.}
  Full Stage~I pretraining outperforms InfoNCE-only in every non-speaking context, with the largest gains on silent listeners and off-screen speech, showing that timestamp masking, correspondence classification, and negative pairs help curb false alarms.
  Metrics report pairwise ROC-AUC between all speaking faces and each non-speaking group.
  \best{Best}.
  Loss: InfoNCE only minus Ours, computed before rounding.}
  \label{tab:supp_abl_infonce_offscreen}
\end{table*}

\vspace{2pt}
\noindent\textbf{InfoNCE-only pretraining.}\label{sec:supp_abl_infonce}
Prior work typically pretrains audio-visual synchronization with a contrastive loss alone~\citep{chung2016out, chung2019perfect, afouras2020self}. To test if that is enough, we replace Stage~I with an InfoNCE-only variant trained solely with the bidirectional InfoNCE loss $\mathcal{L}_{\mathrm{InfoNCE}}$ (Appendix~\ref{sec:supp_losses}), pairing every clip with its own audio across all timestamps. Neither clips nor timestamps are filtered by speech labels, and this variant omits explicit negative pairs, the correspondence head, $\mathcal{L}_{\mathrm{match}}$, and $\mathcal{L}_{\mathrm{null}}$. The pretraining videos, augmentations, update count, and Stage~II setup remain identical. As in the direct supervised training ablation, we compare both models at the end of Stage~II's frozen phase, while their audio-visual streams still hold the pretrained weights.

\vspace{2pt}
\noindent\textit{Results.}
InfoNCE-only pretraining trails our full Stage~I pretraining on all eight metrics (\cref{tab:supp_abl_infonce_frozen}), dropping 0.2 to 1.3 points on third-person benchmarks and 4.7 points on Ego4D. On Ego4D, it even scores below the model with no pretraining at all (\cref{tab:supp_abl_nosync_frozen}; 62.5 vs.\ 64.9 mAP). The no-pretraining baseline trains its audio-visual stream with ASD supervision on data including Ego4D, where off-screen speech is frequent, while the InfoNCE-only audio-visual stream stays frozen.

\vspace{2pt}
\noindent\textit{Off-screen speech and silent listeners.}
Contrastive pretraining breaks down on non-speaking faces during speech for two related reasons. First, pairing every clip with its own audio across all timestamps assigns diagonal synchronization targets even when the visible face is silent (e.g., during off-screen speech or another speaker's turn), teaching the model to align speech with incidental facial or camera motion. Second, InfoNCE normalizes scores within each clip via a shift-invariant softmax, ranking timestamps relative to one another without calibrating their absolute scale. As a result, when no speaker is visible in a clip, or when Stage~II evaluates an isolated face crop (OmniSpeak$_{\mathrm{face}}$) where other speakers are hidden, within-clip ranking cannot suppress a silent face whenever speech is audible.

Our full Stage~I objective avoids these errors in three ways (Appendix~\ref{sec:supp_losses}): (1)~masking $\mathcal{L}_{\mathrm{sync}}$ to valid speech timestamps $\mathcal{Q}$ (where audible speech aligns with a visible speaker) removes synchronization targets from silent pauses, listeners, and off-screen speech; (2)~adding listener-only and silent-listener negative pairs trains $\mathcal{L}_{\mathrm{null}}$ to push every entry of $S$ toward $0$ while $\mathcal{L}_{\mathrm{match}}$ anchors positive matches near $1$; and (3)~training the correspondence head ($\mathcal{L}_{\mathrm{corr}}$) on $S$ forces the similarity matrix itself to reflect whether audible speech belongs to a visible face.

To test these cases directly, \cref{tab:supp_abl_infonce_offscreen} splits non-speaking faces into three frame contexts: \textit{Listener} (another visible, labeled face is speaking), \textit{Off-screen} (no visible face is speaking while off-screen speech is annotated, such as off-screen intervals in MovieTalk or camera-wearer and unboxed speech in Ego4D), and \textit{No speech} (no speech is annotated). Since these groups vary widely in size, we pool frames across videos and compute pairwise ROC-AUC between all speaking faces and each negative subset separately. Because ROC-AUC is threshold-free and invariant to the size of the negative group, it directly measures how reliably speaking faces outscore non-speaking ones in each context. On AVA, WASD, UniTalk, and Talkies, which lack frame-level off-screen speech annotations, frames without a visible speaker cannot be split into \textit{Off-screen} versus \textit{No speech}, so we report \textit{Listener} only.

The results in \cref{tab:supp_abl_infonce_offscreen} confirm that our gains are largest precisely when speech is audible. During silence (\textit{No speech}), audio activity cues already separate silent faces well (98.1 ROC-AUC on MovieTalk and 91.2 on Ego4D), leaving smaller margins of 0.3 and 1.4 points over InfoNCE-only. Once speech is present (\textit{Listener} and \textit{Off-screen}), audio energy cannot rule out a silent face, making separation harder and requiring genuine audio-visual matching. Our gain over InfoNCE-only accordingly more than doubles on MovieTalk (0.7 points on both \textit{Listener} and \textit{Off-screen}) and roughly triples on Ego4D (4.6 on \textit{Listener} and 3.9 on \textit{Off-screen}). This explains the 4.7-point mAP drop on Ego4D in \cref{tab:supp_abl_infonce_frozen}: in egocentric video, frequent camera-wearer speech and camera motion coincide with silent faces, causing uncalibrated InfoNCE pretraining to induce spurious synchrony. Across AVA, WASD, UniTalk, and Talkies, our model also raises \textit{Listener} separation by 0.1 to 0.4 points, showing that calibrated Stage~I pretraining reduces false positives in third-person videos as well.

\begin{table}[t]
  \centering
  \small
  \newcommand{\best}[1]{\textbf{#1}}
  \newcommand{\second}[1]{\underline{#1}}
  \newcommand{\group}[1]{\multicolumn{7}{l}{\textit{#1}} \\[1pt]}
  \newcommand{\ours}{\rowcolor{cvprblue!8}}
  \setlength{\tabcolsep}{3pt}

  \resizebox{\columnwidth}{!}{%
  \begin{tabular}{l l ccccc}
    \toprule
    Method & Face boxes & AVA & WASD & UniTalk & MovieTalk & Ego4D \\
    \midrule
    \group{Specialist Setting (Per-Dataset Training)}
    TalkNet~\citep{tao2021someone}
      & SAM3 & 80.9 & 75.2 & 67.1 & 78.3 & 37.0 \\
      & Ours & 82.6 & 75.0 & 70.0 & 77.5 & 36.3 \\
    Light-ASD~\citep{liao2023light}
      & SAM3 & 81.2 & \second{77.2} & 70.6\rlap{$^\dagger$} & 79.1 & 44.6\rlap{$^\dagger$} \\
      & Ours & 82.6 & \second{77.2} & 71.3\rlap{$^\dagger$} & 80.0 & 45.9\rlap{$^\dagger$} \\
    LR-ASD~\citep{liao2025lr}
      & SAM3 & 82.9 & 74.9\rlap{$^\dagger$} & 73.5\rlap{$^\dagger$} & 75.6 & 45.8\rlap{$^\dagger$} \\
      & Ours & \second{84.7} & 75.1\rlap{$^\dagger$} & 74.6\rlap{$^\dagger$} & 75.8 & \second{48.0}\rlap{$^\dagger$} \\
    LoCoNet~\citep{wang2024loconet}
      & SAM3 & 84.3 & 75.7\rlap{$^\dagger$} & 71.3 & 83.5 & 43.2\rlap{$^\dagger$} \\
      & Ours & \best{86.4} & 76.1\rlap{$^\dagger$} & \second{75.3} & \second{84.9} & 45.9\rlap{$^\dagger$} \\
    \midrule
    \group{Generalist Setting (Unified Multi-Dataset Training)}
    \ours \textbf{OmniSpeak$_{\mathrm{full}}$}
      & Ours & \second{84.7} & \best{86.9} & \best{80.0} & \best{86.7} & \best{53.3}\rlap{$^\ddagger$} \\
    \bottomrule
  \end{tabular}%
  }
  \caption{\textbf{Cascaded baselines evaluated on OmniSpeak$_{\mathrm{full}}$ face boxes.}
    Localization mAP@IoU=0.5 with the checkpoints from \cref{tab:localization}.
    SAM3: the baseline classifies SAM3 face tracks, as in \cref{tab:localization}.
    Ours: the baseline classifies tracks linked from OmniSpeak$_{\mathrm{full}}$ detections.
    \best{Best} and \second{second-best}.
    $^\dagger$AVA-trained checkpoint.
    $^\ddagger$Zero-shot.}
  \label{tab:supp_det_vs_joint}
\end{table}

\vspace{2pt}
\noindent\textbf{Detection versus joint prediction.}\label{sec:supp_abl_det}
In \cref{tab:localization}, the baselines classify speaking activity on SAM3 face tracks while OmniSpeak$_{\mathrm{full}}$ predicts both boxes and speaking scores. Part of our margin could therefore reflect stronger face detection rather than joint prediction. To separate detection quality from joint modeling, we evaluate the baselines directly on the face boxes predicted by OmniSpeak$_{\mathrm{full}}$ (\cref{tab:supp_det_vs_joint}).

We link OmniSpeak$_{\mathrm{full}}$ detections into face tracks: boxes across consecutive frames are linked at IoU 0.3, gaps of up to 10 frames are interpolated, tracks shorter than 5 frames are dropped, and no track crosses a scene cut. Each baseline then runs on these linked tracks (the ``Ours'' rows in \cref{tab:supp_det_vs_joint}) using the same checkpoint and face crops as in \cref{tab:localization} under the same scoring protocol. Across the five benchmarks, our linked tracks cover 86.8\% to 98.7\% of the annotated speaking faces at IoU 0.5, compared to 81.0\% to 95.9\% for the SAM3 tracks.

\vspace{2pt}
\noindent\textit{Results.}
As shown in \cref{tab:supp_det_vs_joint}, replacing SAM3 tracks with our boxes helps Light-ASD, LR-ASD, and LoCoNet (while TalkNet is mixed), yet closes only part of the gap. Every baseline uses a per-dataset specialist checkpoint (or AVA weights when none exists), whereas OmniSpeak$_{\mathrm{full}}$ is a single generalist model. Even on our boxes, the best specialists still trail OmniSpeak$_{\mathrm{full}}$ by 9.7 points on WASD, 4.7 on UniTalk, and 1.8 on MovieTalk. Ego4D offers the sharpest test: because OmniSpeak$_{\mathrm{full}}$ never saw Ego4D during training, in-domain box training cannot explain the difference. Yet our zero-shot boxes lift the strongest AVA-trained cascade by only 2.2 points (LR-ASD, 45.8 to 48.0), leaving 5.3 points of the 7.5-point overall gain to joint prediction. AVA is the one exception: paired with our boxes, LoCoNet's AVA specialist climbs from 84.3 to 86.4 and passes OmniSpeak$_{\mathrm{full}}$ (84.7), indicating that our small edge over LoCoNet on AVA in \cref{tab:localization} came from face detection.

\section{Discussion}

We introduce \omnispeak, a unified formulation that eliminates external face detectors to enable end-to-end ASD and ASL directly from full frames. Guided by synchronization pretraining, full-frame modeling infers speaking activity not only from lips, but also from broader cues such as eyes, head motions, and gestures (in the Appendix). We further show that this framework extends seamlessly to AVD and introduce MovieTalk to benchmark active speaker perception in challenging movie scenes. Looking ahead, our decoder can be extended from bounding boxes to pixel-level audio-visual \emph{segmentation}~\citep{zhou2022audio, zhou2025audio, gao2024avsegformer}. Also, following the data-engine paradigm of SAM~\citep{kirillov2023segment}, \omnispeak can be iteratively used to curate and pseudo-label large-scale video corpora, enabling a more scalable training regime.

\section*{Acknowledgement}
This research is supported by the UK EPSRC Programme Grant VisualAI (EP/T028572/1), a Royal Society Research Professorship (RSRP\textbackslash{}R\textbackslash{}241003), and a Clarendon Scholarship. We thank RODE for generously providing GPU resources. Finally, we thank Akam Rahimi for his support throughout the project, Jaesung Huh for his extensive advice, and Jaesung Huh, Runjia Li, and Minghao Chen for proofreading the manuscript.

{
    \small
    \bibliographystyle{ieeenat_fullname}
    \bibliography{main}
}

\supponlyend
\clearpage
\ifsupponly\setcounter{page}{1}\fi
\twocolumn[
    \centering
    \Large
    \textbf{\thetitle}\\
    \vspace{0.5em}Appendix \\
    \vspace{1.0em}
]
\appendix
\setcounter{figure}{0}
\setcounter{table}{0}
\renewcommand{\thefigure}{\thesection.\arabic{figure}}
\renewcommand{\thetable}{\thesection.\arabic{table}}
\makeatletter
\@addtoreset{figure}{section}
\@addtoreset{table}{section}
\@ifundefined{theHfigure}{}{\renewcommand{\theHfigure}{supp.\thesection.\arabic{figure}}}
\@ifundefined{theHtable}{}{\renewcommand{\theHtable}{supp.\thesection.\arabic{table}}}
\makeatother
\makeatletter
\setlength{\@fptop}{0pt}
\setlength{\@dblfptop}{0pt}
\setlength{\@dblfpsep}{24pt}
\makeatother

\makeatletter
\renewcommand*\numberline[1]{%
  \sbox\@tempboxa{#1}%
  \ifdim\wd\@tempboxa>\dimexpr\@tempdima-1em\relax
    \box\@tempboxa\hskip 1em
  \else
    \hb@xt@\@tempdima{\box\@tempboxa\hfil}%
  \fi}
\makeatother
\setcounter{tocdepth}{0}
\tableofcontents
\setcounter{tocdepth}{3}
\vspace{1em}

\phantomsection\addcontentsline{toc}{section}{Appendix}
\addtocontents{toc}{\protect\setcounter{tocdepth}{2}}

\noindent This appendix is organized as follows:
\begin{itemize}[leftmargin=4mm]
    \item \emph{Probing full-frame audio-visual cues}: Appendix~\ref{sec:supp_qualitative} uses targeted input masking and synchronization heatmaps to examine non-lip cues (upper-face motion, torso movement, and hand gestures).
    \item \emph{Additional quantitative results}: Appendix~\ref{sec:supp_results} reports results across all AVA-ActiveSpeaker validation videos (including dubbed clips), speaker localization with S3FD tracks for all released baseline checkpoints, full EasyCom comparisons, and per-show result breakdowns on LLR-TV and Bazinga!-gold-TV.
    \item \emph{Additional method details}: Appendix~\ref{sec:supp_method} gives the full pretraining and joint ASD training losses along with pseudocode for our full diarization pipeline.
    \item \emph{Experimental setup}: Appendix~\ref{sec:supp_setup} covers the evaluation benchmarks, training and inference settings, and the multimodal LLM evaluation pipeline.
    \item \emph{MovieTalk dataset details}: Appendix~\ref{sec:supp_movietalk} describes our web-based annotation tool, annotation workflow, and sample examples from MovieTalk.
    \item \emph{Additional qualitative results}: Appendix~\ref{sec:supp_qual_examples} shows qualitative examples of \omnispeak on MovieTalk, AVA, WASD, UniTalk, and Ego4D.
\end{itemize}

\section{Probing full-frame audio-visual cues}
\label{sec:supp_qualitative}

\begin{figure*}[t]
    \centering
    \includegraphics[width=\linewidth]{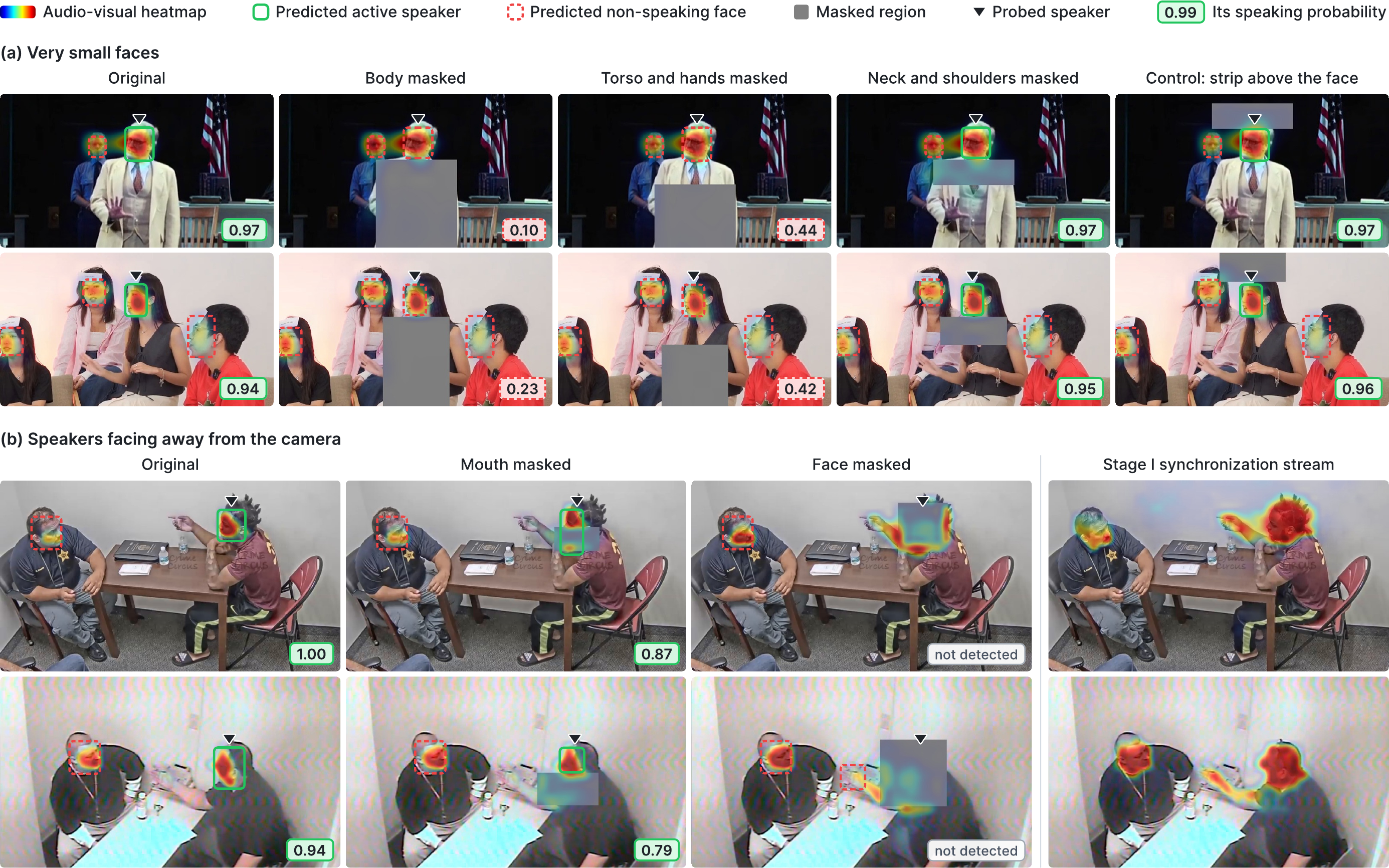}
    \caption{\textbf{Cues beyond the lips.}
    Audio-visual token similarity heatmaps and speaking predictions of OmniSpeak$_{\mathrm{full}}$ under targeted region masking.
    \textit{(a)} \textbf{Very small faces:} the heatmap stays anchored on the face in every column, yet masking the full body (or just the torso and hands) pushes the active prediction below $0.5$, whereas masking the neck and shoulders or a control strip above the head leaves it unaffected.
    \textit{(b)} \textbf{Speakers facing away:} masking the mouth preserves high speaking confidence, while masking the full face shifts the heatmap onto the gesturing hand or forearm, matching the non-facial cue already highlighted by the Stage~I synchronization stream on the unmasked frame.}
    \label{fig:supp_beyond_lips}
\end{figure*}

Which visual cues does \omnispeak rely on to identify speakers? Because $\mathcal{L}_{\mathrm{point}}$ trains the Stage~II audio-visual heatmap to peak inside speaking face boxes (Sec.~\ref{sec:supp_losses}), the final heatmap mostly shows where speech is anchored rather than every region supporting the decision. To uncover the full range of cues used by OmniSpeak$_{\mathrm{full}}$, we pair targeted input masking (Tab.~\ref{tab:supp_masking}) with visualizations of both the Stage~II heatmap and the heatmap from the box-free \emph{Stage~I synchronization stream} (Fig.~\ref{fig:supp_beyond_lips}). Together, these probes show that \omnispeak draws on full-frame visual evidence well beyond the lips whenever lip cues become unreliable.

\begin{table}[t]
  \centering
  \small
  \newcommand{\na}{--}
  \setlength{\tabcolsep}{5pt}
  \begin{tabular}{l cc}
    \toprule
    Masked region & Active (\%) & Control (\%) \\
    \midrule
    \multicolumn{3}{l}{\textit{Large faces ($\ge 15\%$ height)}} \\
    \quad Mouth (all) & 57.3\,{\scriptsize(351)} & 99.3\,{\scriptsize(289)} \\
    \quad Mouth (frontal) & 48.1\,{\scriptsize(104)} & \na \\
    \quad Mouth (profile) & 67.0\,{\scriptsize(103)} & \na \\
    \midrule
    \multicolumn{3}{l}{\textit{Very small faces ($3.6\%$--$10\%$ height)}} \\
    \quad Full body & 81.7\,{\scriptsize(186)} & 96.7\,{\scriptsize(182)} \\
    \quad Full body (smallest third) & 75.8\,{\scriptsize(62)} & \na \\
    \quad Neck \& shoulders & 96.2\,{\scriptsize(186)} & 97.3\,{\scriptsize(186)} \\
    \quad Torso \& hands & 91.4\,{\scriptsize(186)} & \na \\
    \bottomrule
  \end{tabular}
  \caption{\textbf{Active-speaker retention under input masking.}
    We report the percentage of initially active speakers (probability $\ge 0.5$ before masking) whose probability stays $\ge 0.5$ after masking. Under \textit{Active}, we mask the listed region on the speaker; under \textit{Control}, we place a size-matched mask off the speaker (on the background for the mouth, shifted sideways for the full body, or above the head for neck and shoulders). Even with the mouth masked, 57.3\% of large speakers remain active (67.0\% profile vs.\ 48.1\% frontal), showing reliance on upper-face and head cues. On very small faces, masking the full body drops retention to 81.7\% (75.8\% on the smallest third), driven by the torso and hands (91.4\%) rather than the neck and shoulders (96.2\% vs.\ 97.3\% control). The count in parentheses is the denominator of each rate: the number of faces predicted active before masking among the selected faces, not the number selected (for instance, 104 of the 120 frontal faces and 103 of the 120 profile faces). A control is evaluated only when a mask position clear of every annotated face exists, so its denominator can be smaller (289 of 351 for the mouth and 182 of 186 for the full body). \na{}: not separately evaluated.
  }
  \label{tab:supp_masking}
\end{table}

\vspace{2pt}
\noindent\textbf{Probing protocol.}
For frame $t$, we visualize the audio-visual heatmap $\langle \mathbf{Z}^{\mathrm{a}}_{t}, \mathbf{Z}^{\mathrm{v}}_{t,s} \rangle$ over spatial locations $s \in \Omega$ (Secs.~\ref{sec:sync_pretraining} and~\ref{sec:supp_losses}) from the final Stage~II model, as well as from the box-free Stage~I checkpoint before $\mathcal{L}_{\mathrm{point}}$ fine-tuning (Fig.~\ref{fig:supp_beyond_lips}\,(b), right). For input masking, a gray rectangle tracks the annotated speaker across the 2.56\,s context window to cover one of three regions: (i)~the \emph{mouth} (lower half of the face box), (ii)~the \emph{whole face} (full face box), or (iii)~the \emph{body} (extending below the face box to the bottom of the frame, padded by one face width on each side). To separate pixels adjacent to the face from lower-body motion, we further split the body mask into a one-face-height \emph{neck-and-shoulders} strip and the \emph{torso and hands} region below it. Size-matched control masks are placed off the speaker (on the background for the mouth, shifted sideways for the full body, and above the head for neck and shoulders).

For initially active speakers (whose matched detection has speaking probability $\ge 0.5$ at the center frame), we measure retention as the share whose probability stays $\ge 0.5$ under masking. Evaluation covers two face-scale cohorts: \emph{large faces} ($\ge 15\%$ of frame height; 351 active speakers from 390 annotated faces across AVA-ActiveSpeaker, MovieTalk, and WASD; head pose is probed on a separate sample of 120 frontal and 120 profile faces from the same benchmarks, selected via landmark yaw estimates, of which 104 and 103 are initially active) and \emph{very small faces} ($3.6\%$--$10\%$ of frame height; 186 active speakers from 266 annotated faces across the same benchmarks, UniTalk, and ASW~\citep{kim2021look}).

\vspace{2pt}
\noindent\textbf{Results.}
We examine three regimes quantitatively in Tab.~\ref{tab:supp_masking} and qualitatively in Fig.~\ref{fig:supp_beyond_lips}.

\vspace{2pt}
\noindent\textit{Upper-face cues on large and profile faces.}
Lip motion is the primary signal: on unmasked large faces, 89.4\% of the heatmap's softmax mass falls on the mouth half of the face box. Still, masking the mouth shifts 62.9\% of that mass to the upper face and leaves 57.3\% of speakers active (vs.\ 99.3\% under a background control). Retention without the mouth is much higher for profile speakers (67.0\%) than for frontal ones (48.1\%), showing that \omnispeak leans more on upper-face and head motion when head pose partially hides the lips.

\vspace{2pt}
\noindent\textit{Body and torso motion on very small faces.}
When faces span only $3.6\%$--$10\%$ of the frame height, lip motion is harder to resolve and body motion contributes to the prediction. Masking the full body drops retention to 81.7\% (vs.\ 96.7\% for a shifted control), falling further to 75.8\% on the smallest third of faces. Splitting the body mask confirms that this effect comes from the torso and hands rather than the border right below the tiny face: masking only the neck and shoulders keeps retention at 96.2\%, matching the above-head control strip (97.3\%), whereas masking the torso and hands lowers it to 91.4\%. Figure~\ref{fig:supp_beyond_lips}\,(a) walks through two small-face examples: starting from speaking probabilities of 0.97 and 0.94, masking the full body drops both predictions to 0.10 and 0.23, and masking just the torso and hands still pushes both below the 0.5 threshold (0.44 and 0.42), while masking the neck and shoulders (0.97 and 0.95) or the above-head control (0.97 and 0.96) leaves confidence unchanged. In every column, $\mathcal{L}_{\mathrm{point}}$ keeps the Stage~II heatmap pinned to the face, showing that the classifier reads torso and hand motion even while the spatial anchor holds the similarity map on the face.

\vspace{2pt}
\noindent\textit{Hand and arm gestures when speakers face away.}
Figure~\ref{fig:supp_beyond_lips}\,(b) shows two WASD speakers turned away from the camera. When unmasked, \omnispeak scores both speakers as active (1.00 and 0.94) and keeps high confidence when the mouth is masked (0.87 and 0.79). Masking the full face prevents face detection, yet the audio-visual heatmap moves onto the raised hand and forearm, matching the gesturing region already highlighted in the box-free Stage~I heatmap on the unmasked frame.

\emph{Overall, even though $\mathcal{L}_{\mathrm{point}}$ anchors the Stage~II heatmap on the face, \omnispeak exploits full-frame cues that detector-first face-crop cascades discard, drawing on upper-face, torso, and gesture motion whenever the lips are occluded, tiny, or turned away.}

\section{Additional results}
\label{sec:supp_results}

\subsection{AVA-ActiveSpeaker with dubbed videos}
\label{sec:supp_ava_all}

\begin{table}[t]
  \centering
  \small
  \newcommand{\best}[1]{\textbf{#1}}
  \newcommand{\second}[1]{\underline{#1}}
  \newcommand{\na}{--}
  \newcommand{\group}[1]{\multicolumn{5}{l}{\textit{#1}} \\[1pt]}
  \newcommand{\ours}{\rowcolor{cvprblue!8}}
  \setlength{\tabcolsep}{7pt}
  \begin{tabular}{l cc cc}
    \toprule
    & \multicolumn{2}{c}{AVA (all)} & \multicolumn{2}{c}{AVA (non-dubbed)} \\
    \cmidrule(lr){2-3} \cmidrule(l){4-5}
    Method & mAP & AUC & mAP & AUC \\
    \midrule
    \group{Specialist setting}
    TalkNet~\citep{tao2021someone}     & 92.3 & 96.8 & 93.1 & 96.8 \\
    Light-ASD~\citep{liao2023light}    & 94.1 & 97.5 & 95.0 & 97.7 \\
    LR-ASD~\citep{liao2025lr}          & 94.5 & \second{97.7} & 95.4 & 97.9 \\
    LoCoNet$^*$~\citep{wang2024loconet} & \best{95.2} & \best{98.0} & \second{96.1} & \second{98.2} \\
    GateFusion~\citep{wang2026gatefusion} & \second{95.0} & \na & \na & \na \\
    \ours \textbf{OmniSpeak$_{\mathrm{face}}$} & 93.5 & 97.1 & \best{96.2} & \best{98.2} \\
    \midrule
    \group{Generalist setting}
    \ours \textbf{OmniSpeak$_{\mathrm{face}}$} & 93.4 & 97.1 & \best{96.1} & \best{98.2} \\
    \ours \textbf{OmniSpeak$_{\mathrm{full}}$} & 92.8 & 96.9 & 95.3 & \second{97.9} \\
    \bottomrule
  \end{tabular}
  \caption{\textbf{AVA-ActiveSpeaker validation with and without dubbed videos.}
    All: the 33 validation videos; non-dubbed: the 18 that are also in AVA-AVD, as in \cref{tab:asd_exp}.
    All-video results of prior methods are from their papers, and their non-dubbed results are from their released checkpoints.
    \best{Best} and \second{second-best}.
    \na{}: unavailable.
    $^*$Full frames at evaluation.}
  \label{tab:supp_ava_all}
\end{table}

Tab.~\ref{tab:asd_exp} evaluates AVA-ActiveSpeaker on the 18 non-dubbed validation videos retained in AVA-AVD~\citep{xu2022ava}, excluding the remaining 15 dubbed videos. For completeness, \cref{tab:supp_ava_all} reports performance across all 33 validation videos.

Across the full validation set, our specialist reaches 93.5\% mAP, trailing LoCoNet by 1.7 points while leading on the non-dubbed subset. That reversal comes from the 15 excluded videos: moving from the non-dubbed subset to all 33 videos lowers the released LoCoNet and LR-ASD checkpoints by 0.9 points each, whereas our specialist drops 2.7 points (89.8\% vs.\ LoCoNet's 93.1\% on those 15). Because Stage~I uses negative pairs such as same-speaker mismatches, the model relies on tight lip-audio synchronization rather than identity shortcuts. Dubbed audio breaks that temporal alignment with the on-screen lips, so our model flags dubbed clips as out of sync.

\subsection{More baselines for speaker localization}
\label{sec:supp_loc_ckpts}

\begin{table}[t]
    \centering
    \small
    \newcommand{\na}{--}
    \newcommand{\group}[1]{\multicolumn{7}{l}{\textit{#1}} \\[1pt]}
    \newcommand{\ours}{\rowcolor{cvprblue!8}}
    \setlength{\tabcolsep}{2.6pt}
    \resizebox{\columnwidth}{!}{%
    \begin{tabular}{l cccccc}
      \toprule
      Method & AVA & WASD & UniTalk & MovieTalk & Ego4D & EasyCom \\
      \midrule
      \group{Specialist Setting (Per-Dataset Training)}
      TalkNet~\citep{tao2021someone}     & 79.9 & 70.4                   & 73.2                   & 72.3             & 32.8 & 69.1\rlap{$^\dagger$} \\
      Light-ASD~\citep{liao2023light}   & 80.5 & \underline{71.3}       & 75.0\rlap{$^\dagger$}  & 73.1             & \underline{41.5}\rlap{$^\dagger$} & 71.6 \\
      LR-ASD~\citep{liao2025lr}      & 81.4 & 69.2\rlap{$^\dagger$}  & 76.4\rlap{$^\dagger$}  & 70.5             & 41.5\rlap{$^\dagger$} & \na \\
      LoCoNet~\citep{wang2024loconet}     & \underline{82.5} & 70.3\rlap{$^\dagger$}  & \underline{79.5}       & \underline{76.0} & 40.4\rlap{$^\dagger$} & 71.8 \\
      MuST~\citep{yun2024spherical}        & \na & \na & \na & \na & \na & \underline{73.5} \\
      \midrule
      \group{Generalist Setting (Unified Multi-Dataset Training)}
      \ours \textbf{OmniSpeak$_{\mathrm{full}}$}  & \textbf{84.7} & \textbf{86.9}         & \textbf{80.0}          & \textbf{86.7}         & \textbf{53.3}\rlap{$^\ddagger$} & \textbf{76.4}\rlap{$^\ddagger$} \\
      \bottomrule
    \end{tabular}%
    }
    \caption{\textbf{ASL mAP@IoU=0.5 with S3FD face tracks.}
      Baselines use S3FD face tracks; OmniSpeak$_{\mathrm{full}}$ uses its own detections on full frames.
      EasyCom: In-FoV mAP with single-channel audio, baselines as published (full comparison in \cref{tab:easycom_infov_all}).
      \textbf{Best} and \underline{second-best}.
      $^\dagger$AVA-trained checkpoint.
      $^\ddagger$Zero-shot.}
    \label{tab:supp_loc_s3fd}
  \end{table}

\begin{table}[t]
  \centering
  \small
  \newcommand{\best}[1]{\textbf{#1}}
  \newcommand{\second}[1]{\underline{#1}}
  \newcommand{\ours}{\rowcolor{cvprblue!8}}
  \setlength{\tabcolsep}{4pt}
  \resizebox{\columnwidth}{!}{%
  \begin{tabular}{ll cccc}
    \toprule
    Method & Training data & WASD & UniTalk & MovieTalk & Ego4D \\
    \midrule
    TalkNet   & AVA               & 68.5 & 71.7 & 70.3 & 37.0 \\
              & TalkSet           & 67.9 & 70.6 & 65.6 & 33.2 \\
              & WASD              & 70.4 & 65.6 & 54.2 & 27.2 \\
              & UniTalk           & 69.2 & 73.2 & 67.3 & 28.9 \\
              & AVA $\to$ Ego4D   & 30.9 & 27.4 & 32.4 & 32.8 \\
    \midrule
    Light-ASD & AVA               & 69.1 & 75.0 & 72.4 & \second{41.5} \\
              & AVA $\to$ TalkSet & 69.0 & 70.7 & 60.4 & 26.8 \\
              & WASD              & \second{71.3} & 68.9 & 59.9 & 26.5 \\
    \midrule
    LR-ASD    & AVA               & 69.2 & 76.4 & 72.5 & 41.5 \\
              & AVA $\to$ TalkSet & 67.3 & 67.4 & 59.5 & 30.8 \\
    \midrule
    LoCoNet   & AVA               & 70.3 & 77.2 & \second{74.6} & 40.4 \\
              & UniTalk           & 71.3 & \second{79.5} & 71.4 & 35.6 \\
    \midrule
    \ours \textbf{OmniSpeak$_{\mathrm{full}}$} & Unified multi-dataset & \best{86.9} & \best{80.0} & \best{86.7} & \best{53.3}\rlap{$^\ddagger$} \\
    \bottomrule
  \end{tabular}%
  }
  \caption{\textbf{ASL mAP@IoU=0.5 with all released baseline checkpoints.}
    Protocol as in \cref{tab:supp_loc_s3fd}, which uses the checkpoint trained on each dataset when released and the AVA-trained one otherwise.
    A $\to$ B: pretrained on A, then fine-tuned on B.
    \best{Best} and \second{second-best} per column.
    $^\ddagger$Zero-shot.}
  \label{tab:supp_loc_ckpts}
\end{table}

While \cref{tab:localization} evaluates the baselines on SAM3 face tracks, \cref{tab:supp_loc_s3fd} repeats the comparison on S3FD~\citep{zhang2017s} tracks (the detector used when training those baselines) with one released checkpoint per baseline and dataset. To rule out checkpoint selection as a factor, \cref{tab:supp_loc_ckpts} evaluates every released checkpoint across all benchmarks using the same S3FD tracks and box calibration.

Across \cref{tab:supp_loc_s3fd,tab:supp_loc_ckpts}, no choice of checkpoint closes the gap to our model. Picking the strongest released baseline checkpoint on each dataset reaches 71.3\% mAP on WASD, 79.5\% on UniTalk, 41.5\% on Ego4D, and 74.6\% on MovieTalk (\cref{tab:supp_loc_ckpts}; 76.0\% after MovieTalk fine-tuning in \cref{tab:supp_loc_s3fd}), compared to 86.9\%, 80.0\%, 53.3\%, and 86.7\% for our single generalist model.

\subsection{Egocentric speaker localization on EasyCom}
\label{sec:supp_easycom}

\begin{table}[t]
  \centering
  \small
  \newcommand{\best}[1]{\textbf{#1}}
  \newcommand{\second}[1]{\underline{#1}}
  \newcommand{\na}{--}
  \newcommand{\group}[1]{\multicolumn{4}{l}{\textit{#1}} \\[1pt]}
  \newcommand{\ours}{\rowcolor{cvprblue!8}}
  \newcommand{\cmark}{\ding{51}}
  \newcommand{\xmark}{\ding{55}}
  \setlength{\tabcolsep}{3.5pt}
  \begin{tabular}{l ccc}
    \toprule
    Method & EasyCom & Audio ch. & In-FoV mAP \\
    \midrule
    TalkNet~\citep{tao2021someone}   & \xmark & 1                  & 69.1 \\
    Light-ASD~\citep{liao2023light} & n/s    & 1\rlap{$^\dagger$} & 71.6 \\
    LoCoNet~\citep{wang2024loconet}   & n/s    & 1\rlap{$^\dagger$} & 71.8 \\
    MuST~\citep{yun2024spherical}      & \cmark & 1                  & \second{73.5} \\
    \ours \textbf{OmniSpeak$_{\mathrm{full}}$}, ZS & \xmark & 1\rlap{$^\ddagger$} & \best{76.4} \\
    \midrule
    MAVASL~\citep{jiang2022egocentric}    & \cmark & 2                  & 83.3 \\
    MAVASL~\citep{jiang2022egocentric}    & \cmark & 4                  & 86.3 \\
    EgoAdapt~\citep{chowdhury2025egoadapt}  & \cmark & ${\le}4$           & 89.7 \\
    MuST~\citep{yun2024spherical}      & \cmark & 4\rlap{$^\S$}      & \second{89.9} \\
    \midrule
    \ours \textbf{OmniSpeak$_{\mathrm{full}}$}, FT & \cmark & 1\rlap{$^\ddagger$} & \best{91.0} \\
    \bottomrule
  \end{tabular}
  \caption{\textbf{Egocentric speaker localization on EasyCom.}
    In-FoV mAP on test Sessions 1--3, scored on the ground-truth head boxes of every frame; our own detections are matched to them one-to-one.
    EasyCom: trained on EasyCom (Sessions 4--12); n/s: not stated; ZS: zero-shot; FT: fine-tuned on EasyCom.
    \best{Best} and \second{second-best} are highlighted.
    $^\dagger$Channel count not stated; the original methods take mono MFCCs.
    $^\ddagger$Mono downmix of the binaural pair in the EasyCom videos.
    $^\S$Reported as multi-channel; EgoAdapt's reproduction uses channels 1--4.}
  \label{tab:easycom_infov_all}
\end{table}

Tab.~\ref{tab:localization} compares our zero-shot model with single-channel baselines on EasyCom, and \cref{tab:easycom_infov_all} extends the comparison to multi-channel methods and our EasyCom fine-tuned model. Using a single audio channel, our fine-tuned model reaches 91.0\% In-FoV mAP, beating four-channel MuST by 1.1 points and EgoAdapt by 1.3 points.

\subsection{Per-show diarization results}
\label{sec:supp_avd_shows}

\begin{table*}[t]
  \centering
  \small
  \newcommand{\best}[1]{\textbf{#1}}
  \newcommand{\second}[1]{\underline{#1}}
  \newcommand{\na}{--}
  \newcommand{\group}[1]{\multicolumn{15}{l}{\textit{#1}} \\[1pt]}
  \newcommand{\ours}{\rowcolor{cvprblue!8}}
  \setlength{\tabcolsep}{3.6pt}

  \begin{tabular}{l cccc ccccccccc c}
    \toprule
    & \multicolumn{4}{c}{LLR-TV} & \multicolumn{10}{c}{Bazinga!-gold-TV} \\
    \cmidrule(lr){2-5} \cmidrule(l){6-15}
    Method & Frasier & Seinfeld & Scrubs & Mean & BSG & BB & Buffy & Friends & GoT & Lost & TBBT & Office & TWD & Mean \\
    \midrule

    \group{Audio-only}
    pyannote$^\|$
      & 24.7 & 35.4 & 31.1 & 30.4
      & 58.7 & 70.4 & 31.3 & 60.5 & 37.2 & 88.1 & 30.3 & 35.4 & 100.7 & 57.0 \\
    SimpleDiar
      & 24.2 & 24.5 & 24.4 & 24.4
      & 61.3 & 68.8 & 31.5 & 46.8 & 38.3 & 90.9 & 20.6 & \second{33.3} & 93.4 & 53.9 \\
    DiariZen$^\S$
      & \second{17.6} & \second{16.4} & \second{23.8} & \second{19.3}
      & \second{56.4} & \second{63.5} & \best{27.9} & \second{36.8} & \second{36.8} & \second{83.2} & \best{19.1} & \best{30.1} & \second{91.9} & \second{49.5} \\

    \midrule
    \group{Audio-visual}
    LLR$^\P$
      & 26.4 & 28.0 & 26.7 & 27.0
      & 79.5 & 92.9 & 55.4 & 55.9 & 63.7 & 111.7 & 29.5 & 44.2 & 108.9 & 71.3 \\
    CAVSC~\citep{huh2024character}
      & 20.3 & 23.3 & 25.7 & 23.1
      & 62.7 & 67.0 & 46.2 & 47.1 & 44.2 & 89.0 & 27.3 & 40.2 & 92.5 & 57.4 \\

    \midrule
    \ours \textbf{OmniSpeak$_{\mathrm{full}}$}
      & \best{17.5} & \best{15.7} & \best{22.0} & \best{18.4}
      & \best{51.3} & \best{51.8} & \second{28.6} & \best{35.8} & \best{29.3} & \best{74.9} & \best{19.1} & 34.4 & \best{82.2} & \best{45.3} \\

    \bottomrule
  \end{tabular}

  \caption{\textbf{Per-show diarization results on the LLR-TV and Bazinga!-gold-TV test sets.}
  DER (\%, lower is better).
  BSG: Battlestar Galactica; BB: Breaking Bad; Buffy: Buffy the Vampire Slayer; GoT: Game of Thrones;
  TBBT: The Big Bang Theory; Office: The Office; TWD: The Walking Dead.
  Settings, highlighting and symbols as in \cref{tab:avd_main}, which reports the two means.
  }
  \label{tab:avd_shows}
\end{table*}

Tab.~\ref{tab:avd_shows} reports the per-show results behind the LLR-TV and Bazinga!-gold-TV averages in \cref{tab:avd_main}.

Our pipeline achieves the lowest DER on all three LLR-TV shows (0.1 to 1.8 points below DiariZen) and on six of the nine Bazinga!-gold-TV shows, while tying DiariZen on The Big Bang Theory (19.1\%). The largest gains are on Breaking Bad, The Walking Dead, and Lost, where DER drops by 11.7, 9.7, and 8.3 points relative to the strongest baseline. DiariZen leads on the remaining two shows: Buffy the Vampire Slayer (27.9\% vs.\ 28.6\%) and The Office (30.1\% vs.\ 34.4\%).

\section{Method details}
\label{sec:supp_method}

This section expands on two parts of the method: the complete Stage~I and Stage~II training objectives (Sec.~\ref{sec:supp_losses}), and the diarization pipeline built on \omnispeak predictions along with pseudocode (Sec.~\ref{sec:supp_avd_pipeline}).

\subsection{Training objectives}
\label{sec:supp_losses}

Below, we detail the training objectives introduced in Sec.~\ref{sec:sync_pretraining}. Throughout, $\sigma$ denotes the sigmoid function and $\mathrm{BCE}(x, z) = -z\log\sigma(x) - (1-z)\log(1-\sigma(x))$ denotes binary cross-entropy on a logit $x$ with target $z \in \{0,1\}$.

\vspace{2pt}
\noindent\textbf{Stage~I: Synchronization pretraining.}
As outlined in Sec.~\ref{sec:sync_pretraining}, Stage~I computes the temporal synchronization matrix $S \in \mathbb{R}^{T \times T}$ by max-pooling the inner products $\langle \mathbf{Z}^{\mathrm{a}}_{n}, \mathbf{Z}^{\mathrm{v}}_{t,s} \rangle$ over spatial locations $s \in \Omega$ and applying learnable affine parameters $(\alpha, \beta)$. Each training pair carries a binary label $y \in \{0, 1\}$, where $y=1$ marks a positive pair with a visible active speaker and $y=0$ marks a negative pair with silent faces or mismatched speech (Sec.~\ref{sec:supp_impl}). Stage~I minimizes
\begin{equation}
\mathcal{L}_{\mathrm{stageI}} = \mathcal{L}_{\mathrm{corr}} + y\,\mathcal{L}_{\mathrm{sync}} + (1-y)\lambda_{\mathrm{null}}\mathcal{L}_{\mathrm{null}},
\end{equation}
where each loss term is averaged over the batch:

\vspace{2pt}
\noindent\textit{Correspondence loss ($\mathcal{L}_{\mathrm{corr}}$).}
For every training pair, a lightweight CNN head reads $S$ to predict a clip-level correspondence logit $c$ (Sec.~\ref{sec:supp_impl}), supervised with
\begin{equation}
\mathcal{L}_{\mathrm{corr}} = \mathrm{BCE}(c, y).
\end{equation}

\vspace{2pt}
\noindent\textit{Synchronization loss ($\mathcal{L}_{\mathrm{sync}}$).}
On positive pairs ($y=1$), $\mathcal{L}_{\mathrm{sync}}$ supervises temporal alignment over the valid speech timestamps $\mathcal{Q} \subseteq \{1, \dots, T\}$, meaning steps $n$ where speech is audible and the visible person speaks in the aligned frame (Sec.~\ref{sec:supp_impl}). It combines bidirectional InfoNCE with a matching BCE term:
\begin{equation}
\mathcal{L}_{\mathrm{sync}} = \mathcal{L}_{\mathrm{InfoNCE}} + \lambda_{\mathrm{match}}\mathcal{L}_{\mathrm{match}}.
\end{equation}
Here, $\mathcal{L}_{\mathrm{InfoNCE}}$ applies softmax cross-entropy along each row (audio-to-video) and column (video-to-audio) of $S$, contrasting the aligned entry $S_{n,n}$ against all $T$ candidate frames and all $T$ audio steps (so silent steps outside $\mathcal{Q}$ still act as negative candidates):
\begin{equation}
\begin{aligned}
\mathcal{L}_{\mathrm{InfoNCE}}
= -\frac{1}{|\mathcal{Q}|}
\sum_{n\in\mathcal{Q}}
\Bigg[
&\log\frac{\exp S_{n,n}}
{\sum_{t=1}^{T}\exp S_{n,t}} \\
+&\log\frac{\exp S_{n,n}}
{\sum_{k=1}^{T}\exp S_{k,n}}
\Bigg].
\end{aligned}
\end{equation}
Since softmax depends only on logit differences, $\mathcal{L}_{\mathrm{InfoNCE}}$ leaves the scale of $S$ unconstrained. To anchor the aligned scores of positive pairs near $1$, we add
\begin{equation}
\mathcal{L}_{\mathrm{match}} = \frac{1}{|\mathcal{Q}|}\sum_{n\in\mathcal{Q}}\mathrm{BCE}(S_{n,n}, 1).
\end{equation}
A positive pair with an empty $\mathcal{Q}$ incurs no synchronization loss. For clarity, $S_{n,n}$ assumes zero temporal offset; under random-shift augmentation by $\delta$ frames, it becomes $S_{n,n+\delta}$ (such augmentation is detailed in Sec.~\ref{sec:supp_impl}).

\vspace{2pt}
\noindent\textit{Null loss ($\mathcal{L}_{\mathrm{null}}$).}
On negative pairs ($y=0$), where $\mathcal{L}_{\mathrm{sync}}$ does not apply, $\mathcal{L}_{\mathrm{null}}$ complements $\mathcal{L}_{\mathrm{match}}$ by pushing every entry of $S$ toward $0$:
\begin{equation}
\mathcal{L}_{\mathrm{null}} = \frac{1}{T^{2}}\sum_{n=1}^{T}\sum_{t=1}^{T}\mathrm{BCE}(S_{n,t}, 0).
\end{equation}
Together, $\mathcal{L}_{\mathrm{match}}$ and $\mathcal{L}_{\mathrm{null}}$ calibrate the magnitude of $S$, keeping scores high on synchronized pairs and low on silent listeners and mismatches.

\vspace{4pt}
\noindent\textbf{Stage~II: Joint ASD training.}
Stage~II trains the model end-to-end with bounding-box and speaking-activity supervision while keeping the DINOv3 and SAM3 image encoders frozen. While Sec.~\ref{sec:sync_pretraining} writes $\mathcal{L}_{\mathrm{stageII}}$ in shorthand for the final decoder layer, in full form each of the $D$ decoder layers $d \in \{1, \dots, D\}$ is matched independently, and intermediate layers $d < D$ receive auxiliary losses alongside the spatial pointing loss $\mathcal{L}_{\mathrm{point}}$:
\begin{equation}
\mathcal{L}_{\mathrm{stageII}}
= \mathcal{L}^{D}
+\lambda_{\mathrm{aux}}\sum_{d=1}^{D-1}\mathcal{L}^{d}
+\lambda_{\mathrm{point}}\mathcal{L}_{\mathrm{point}},
\end{equation}
where each decoder layer $d$ sums the four detection and speaking terms:
\begin{equation}
\mathcal{L}^{d}
= \lambda_{\mathrm{e}}\mathcal{L}^{d}_{\mathrm{exist}}
+\lambda_{\mathrm{\ell_1}}\mathcal{L}^{d}_{\mathrm{\ell_1}}
+\lambda_{\mathrm{GIoU}}\mathcal{L}^{d}_{\mathrm{GIoU}}
+\lambda_{\mathrm{asd}}\mathcal{L}^{d}_{\mathrm{asd}}.
\end{equation}
Following the SAM3 training objectives~\citep{carion2026sam}, we set $\lambda_{\mathrm{aux}}=1$ so that all decoder layers are weighted equally; see Sec.~\ref{sec:supp_impl} for all remaining loss weights and the training schedule governing audio-visual fine-tuning and $\mathcal{L}_{\mathrm{point}}$.

\vspace{2pt}
\noindent\textit{Bipartite matching.}
Each decoder layer $d$ performs Hungarian matching independently on every frame; for readability, we drop the layer index $d$ below. At frame $t$ in a batch, query $i$ predicts a normalized bounding box $\hat{\mathbf{b}}_{t,i} \in [0,1]^4$, an existence logit $\hat{e}_{t,i}$ with probability $\hat{p}_{t,i} = \sigma(\hat{e}_{t,i})$, and a speaking logit $\hat{s}_{t,i}$ with probability $\hat{y}_{t,i} = \sigma(\hat{s}_{t,i})$, matching the notation in Sec.~\ref{sec:formulation}--\ref{sec:detr}. Each ground-truth face $j$ in frame $t$ has a box $\mathbf{b}_{t,j}$ and, when labeled, a binary speaking label $y_{t,j} \in \{0, 1\}$. Hungarian matching assigns the ground-truth faces in frame $t$ to distinct queries at minimum total cost using
\begin{equation}
\begin{aligned}
C_{t,ij} ={}& \lambda_{\mathrm{\ell_1}}\|\hat{\mathbf{b}}_{t,i}-\mathbf{b}_{t,j}\|_1
- \lambda_{\mathrm{GIoU}}\,\mathrm{GIoU}(\hat{\mathbf{b}}_{t,i},\mathbf{b}_{t,j}) \\
&- \lambda_{\mathrm{e}}\,\hat{p}_{t,i},
\end{aligned}
\end{equation}
which reuses the detection loss weights and leaves out the speaking score so that assignment depends only on localization rather than speaking state.

\vspace{2pt}
\noindent\textit{Decoder losses ($\mathcal{L}_{\mathrm{exist}}, \mathcal{L}_{\mathrm{\ell_1}}, \mathcal{L}_{\mathrm{GIoU}}, \mathcal{L}_{\mathrm{asd}}$).}
Across all query frames $t$ in the batch, let $\mathcal{M}$ hold the matched triples $(t,i,j)$, let $\mathcal{M}_{\mathrm{spk}} \subseteq \mathcal{M}$ be the subset whose ground-truth face carries a speaking label, and let $m_{t,i} \in \{0,1\}$ indicate whether query $i$ in frame $t$ is matched. The four losses of a single decoder layer are
{\allowdisplaybreaks[2]
\begin{align}
\mathcal{L}_{\mathrm{exist}} &= \frac{\sum_{t,i} w_{t,i}\,\mathrm{BCE}(\hat{e}_{t,i}, m_{t,i})}{\sum_{t,i} w_{t,i}}, \\
\mathcal{L}_{\mathrm{\ell_1}} &= \frac{1}{|\mathcal{M}|}\sum_{(t,i,j)\in\mathcal{M}}\|\hat{\mathbf{b}}_{t,i}-\mathbf{b}_{t,j}\|_1, \\
\mathcal{L}_{\mathrm{GIoU}} &= \frac{1}{|\mathcal{M}|}\sum_{(t,i,j)\in\mathcal{M}}\bigl(1-\mathrm{GIoU}(\hat{\mathbf{b}}_{t,i},\mathbf{b}_{t,j})\bigr), \\
\mathcal{L}_{\mathrm{asd}} &= \frac{1}{|\mathcal{M}_{\mathrm{spk}}|}\sum_{(t,i,j)\in\mathcal{M}_{\mathrm{spk}}}\mathrm{BCE}(\hat{s}_{t,i}, y_{t,j}),
\end{align}
}%
where $w_{t,i} = 1$ for matched queries ($m_{t,i}=1$) and $w_{t,i} = 0.032$ for unmatched background queries ($m_{t,i}=0$).

\vspace{2pt}
\noindent\textit{Pointing loss ($\mathcal{L}_{\mathrm{point}}$).}
Finally, $\mathcal{L}_{\mathrm{point}}$ anchors the spatial focus of the audio-visual synchronization features so they do not drift during Stage~II fine-tuning. For frame $t$ and location $s \in \Omega$, let $M_{t,s} = \langle \mathbf{Z}^{\mathrm{a}}_{t}, \mathbf{Z}^{\mathrm{v}}_{t,s} \rangle$ be the inner product between the $\ell_2$-normalized audio token at step $t$ and the visual token at $(t,s)$. Let $\mathcal{T}_{\mathrm{spk}}$ be the active-speech frames in the batch (\ie, frames with at least one speaking face), and let $\mathcal{B}_t \subseteq \Omega$ be the spatial cells whose centers fall inside a ground-truth speaking face box on frame $t$ (or the closest cell when a box covers no center). Then
\begin{equation}
\mathcal{L}_{\mathrm{point}}
= -\frac{1}{|\mathcal{T}_{\mathrm{spk}}|}\sum_{t\in\mathcal{T}_{\mathrm{spk}}}
\log\frac{\sum_{s\in\mathcal{B}_t}\exp(M_{t,s}/\gamma)}{\sum_{s\in\Omega}\exp(M_{t,s}/\gamma)},
\end{equation}
with temperature $\gamma=0.1$, which concentrates the spatial softmax mass on speaking faces.

\subsection{Diarization pipeline}
\label{sec:supp_avd_pipeline}

\begin{algorithm}[t]
\caption{Diarization on \omnispeak predictions}
\label{alg:avd}
\small
\algrenewcommand\algorithmicrequire{\textbf{Input:}}
\begin{algorithmic}[1]
\Require predictions $\hat{\mathcal{Y}}_t$, diarization model, ratio $\rho$, duration $d_{\min}$
\Statex \textbf{(i) Visual identity clustering}
\State Link detected faces into tracks; cluster them into identities $\mathcal{V}$
\State $\mathcal{S}^{\mathrm{vis}}_v \gets$ frames where a face of $v$ speaks; $\mathcal{S}^{\mathrm{vis}} \gets \bigcup_v \mathcal{S}^{\mathrm{vis}}_v$
\Statex \textbf{(ii) Audio diarization and cross-modal matching}
\State $\mathcal{S}^{\mathrm{aud}}_a \gets$ frames of each audio cluster $a \in \mathcal{A}$
\For{each audio cluster $a$}
  \State $v \gets \arg\max_{v} |\mathcal{S}^{\mathrm{aud}}_a \cap \mathcal{S}^{\mathrm{vis}}_v|$
  \State $m(a) \gets v$ if $|\mathcal{S}^{\mathrm{aud}}_a \cap \mathcal{S}^{\mathrm{vis}}_v| \ge \max(\rho\,|\mathcal{S}^{\mathrm{aud}}_a \cap \mathcal{S}^{\mathrm{vis}}|,\, d_{\min})$
  \State $m(a) \gets a_{\mathrm{off\text{-}screen}}$ otherwise
\EndFor
\Statex \textbf{(iii) Segment merging}
\State \emph{Map}: output each $\mathcal{S}^{\mathrm{vis}}_v$ as $v$ and each $\mathcal{S}^{\mathrm{aud}}_a \setminus \mathcal{S}^{\mathrm{vis}}$ as $m(a)$
\State \emph{Relabel}: output each $\mathcal{S}^{\mathrm{aud}}_a$ as $m(a)$, after the voice check
\end{algorithmic}
\end{algorithm}

We elaborate on the full diarization pipeline summarized in Sec.~\ref{sec:diarization}, with pseudocode in Alg.~\ref{alg:avd}.
\omnispeak predicts \textit{who is speaking and where} on each frame, whereas diarization requires globally consistent speaker identities $k \in \mathcal{K}$ across the whole recording, including off-screen speakers. We build a three-step pipeline on $\hat{\mathcal{Y}}_t$ (Sec.~\ref{sec:formulation}):

\vspace{2pt}
\noindent\textit{(i) Visual identity clustering.}
We link detected faces across frames into tracks, average each track's ArcFace embeddings~\citep{deng2019arcface}, and cluster the tracks into visual identities $\mathcal{V}$ with cannot-link constraints between faces sharing a frame. Identity $v \in \mathcal{V}$ is marked speaking wherever one of its faces keeps $\hat{y}_{t,i}$ above a threshold across consecutive frames, giving visual intervals $\mathcal{S}^{\mathrm{vis}}_v$.

\vspace{2pt}
\noindent\textit{(ii) Audio diarization and cross-modal matching.}
An off-the-shelf audio diarizer~\citep{han2025leveraging} produces clusters $\mathcal{A}$ with intervals $\mathcal{S}^{\mathrm{aud}}_a$. On frames in $\mathcal{S}^{\mathrm{aud}}_a$ where any visible face speaks ($\mathcal{S}^{\mathrm{vis}} = \bigcup_v \mathcal{S}^{\mathrm{vis}}_v$), we select the identity $v$ maximizing $|\mathcal{S}^{\mathrm{aud}}_a \cap \mathcal{S}^{\mathrm{vis}}_v|$. Cluster $a$ matches $v$ if this overlap is at least $\rho\,|\mathcal{S}^{\mathrm{aud}}_a \cap \mathcal{S}^{\mathrm{vis}}|$ and $d_{\min}$ long; otherwise, it is labeled off-screen ($a_{\mathrm{off\text{-}screen}}$).

\vspace{2pt}
\noindent\textit{(iii) Segment merging.}
Two strategies merge the modalities, differing in which owns the boundaries. \emph{Map} keeps visual intervals $\mathcal{S}^{\mathrm{vis}}_v$ and turns to audio only for speech unclaimed by any face ($\mathcal{S}^{\mathrm{aud}}_a \setminus \mathcal{S}^{\mathrm{vis}}$), assigning it to the matched or off-screen identity. \emph{Relabel} keeps audio intervals $\mathcal{S}^{\mathrm{aud}}_a$ and renames matched clusters to their visual identities, merging clusters linked to the same person. To stop an off-screen voice from merging onto a visible face, a voice check lets only the cluster sharing the most frames keep identity $v$, admitting others only if the cosine similarity of their mean speaker embeddings~\citep{desplanques20_interspeech} reaches $\tau$.

\section{Experimental setup}
\label{sec:supp_setup}

\subsection{Evaluation datasets}
\label{sec:supp_datasets}

Here we summarize the benchmarks evaluated in Sec.~\ref{sec:exp_setup}.

\vspace{2pt}
\noindent\textbf{Active speaker detection.}
For ASD, we test on six standard benchmarks plus MovieTalk: AVA-ActiveSpeaker~\citep{roth2020ava} (movie clips), WASD~\citep{roxo2024wasd} (in-the-wild videos with face occlusion, background noise, and concurrent speakers), UniTalk~\citep{nguyen2025revisiting} (multilingual conversations across varied settings with overlapping speech), Talkies~\citep{alcazar2021maas} (in-the-wild clips with multiple visible people and frequent off-screen speech), Columbia~\citep{chakravarty2016cross} (a five-speaker panel discussion), Ego4D-ASD~\citep{Grauman_2022_CVPR} (egocentric video with camera motion, occlusion, and off-screen speakers), and MovieTalk (cinematic scenes spanning wide face scales, head poses, occlusions, and multi-speaker shots).

\vspace{2pt}
\noindent\textbf{Active speaker localization.}
For ASL, we evaluate on AVA-ActiveSpeaker, WASD, UniTalk, Ego4D-ASD, and MovieTalk, along with EasyCom~\citep{donley2021easycom}, an egocentric benchmark with noisy multi-speaker conversations, overlapping speech, and frequent occlusion.

\vspace{2pt}
\noindent\textbf{Audio-visual speaker diarization.}
For AVD, we test on five benchmarks: AVA-AVD~\citep{xu2022ava} (movies, documentaries, and sitcoms with complex acoustics and off-screen speakers), MSDWild~\citep{liu2022msdwild} (multilingual web videos with heavy overlap), Ego4D-AVD~\citep{Grauman_2022_CVPR} (egocentric video with out-of-view camera-wearer speech), LLR-TV~\citep{korbar2024look} (three sitcoms), and Bazinga!-gold-TV~\citep{lerner2022bazinga} (nine TV series), evaluating the last two following \citet{huh2024character}.

\subsection{Implementation details}
\label{sec:supp_impl}

Below are the full training and evaluation settings behind Sec.~\ref{sec:exp_setup}.

\vspace{2pt}
\noindent\textbf{Model and inputs.}
Each training clip is 2.56\,s long ($T{=}64$ frames at 25\,fps) with 16\,kHz audio. We extract audio features using Whisper-base and pool them to 25 steps per second so each audio step aligns with one video frame. In the audio-visual stream, DINOv3 ViT-B/16 encodes each frame at its native aspect ratio with the longer side resized between 224 and 672 pixels, and four space-time transformer blocks refine features within 16-frame segments. The spatial stream runs SAM3 at $1008{\times}1008$ pixels on full frames and $224{\times}224$ pixels on face crops, followed by a six-layer decoder ($D{=}6$) with 200 queries per frame.

\vspace{2pt}
\noindent\textbf{Stage~I: data and training pairs.}
We pretrain on LRS2~\citep{chung2017lip}, Seamless-Interaction~\citep{agrawal2025seamless}, AVSpeech~\citep{ephrat2018looking}, FineVideo~\citep{Farré2024FineVideo}, and the MovieTalk training split. Each \textit{positive pair} matches a clip containing a visible speaker with its own audio; on MovieTalk, we keep windows where an on-screen face speaks in at least 10\% of frames. Each training sample also includes one negative pair, drawn from the negative types supported by that clip. We sample these types with probability weights of 1 for random and same-speaker mismatches and 0.5 for listener-only examples and silent-listener mismatches (a 2:2:1:1 ratio when all four apply):
\begin{itemize}[leftmargin=*, itemsep=2pt, topsep=2pt]
    \item \textit{Random mismatch:} constructs a negative pair using the clip's video frames and audio from another randomly selected clip, preferably from a different speaker when identity information is available.
    \item \textit{Same-speaker mismatch:} pairs the clip's video with a non-overlapping utterance from the same speaker to prevent identity shortcuts.
    \item \textit{Listener-only example:} captures visible people staying silent while someone else speaks. We sample clips with off-screen speech and no on-screen speech alongside their original audio in MovieTalk, or take a silent conversation partner's video over the same window and pair it with the speaker's audio in Seamless-Interaction.
    \item \textit{Silent-listener mismatch:} takes a clip with no on-screen speech and a visible face track in at least half its frames, and pairs it with speech from an unrelated video.
\end{itemize}

\vspace{2pt}
\noindent\textbf{Stage~I: valid speech timestamps.}
For a positive pair, valid speech timestamps $\mathcal{Q}$ (Sec.~\ref{sec:supp_losses}) mark the steps where speech in the audio aligns with a visible speaking face, using two per-step speech flags indicating whether the audio contains speech and whether the visible person is speaking. In LRS2, Seamless-Interaction, AVSpeech and FineVideo, these come from word timings (when transcripts are available) and the participant's voice activity track, respectively; in MovieTalk, they come from frame-level labels (on-screen speech for frames, and on-screen or off-screen speech for audio). For clips without labels, both flags come from audio energy, marking a 40\,ms frame as speech if it falls within 20\,dB of the clip peak and above an energy floor. Because lips keep moving across brief pauses, we merge intervals separated by less than 0.3\,s and pad each one by one frame on both sides. $\mathcal{Q}$ then collects all steps where the audio has speech and its aligned frame lies inside the clip and shows a speaking face. Negative pairs need no $\mathcal{Q}$.

\vspace{2pt}
\noindent\textbf{Stage~I: augmentation.}
To build temporal tolerance and block trivial alignment cues, we shift every pair's audio by a random offset up to $\pm 0.4$\,s ($\delta$ frames, $|\delta| \le 10$). Audio step $n$ then aligns with frame $n+\delta$, so Stage~I losses (Sec.~\ref{sec:supp_losses}) evaluate $S_{n,n+\delta}$ instead of $S_{n,n}$. In addition, 25\% of clips outside MovieTalk receive timing-preserving perturbations: distractor speech from an unrelated recording is mixed into 25--75\% of the window (10\,ms fades at 10--20\,dB SNR), followed with probability 0.5 by one audio perturbation (gain within $\pm 3$\,dB, low/high spectral tilt within $\pm 3$\,dB, or four weak reflections delayed by 10--80\,ms) and with probability 0.5 by one clip-wide visual perturbation (up to 10\% brightness, contrast, and gamma jitter, horizontal flip, or $3{\times}3$ blur). We apply the same augmentations to negative pairs so that they never reveal the pair type.

\vspace{2pt}
\noindent\textbf{Stage~I: correspondence head and optimization.}
Stage~I trains the synchronization module and the correspondence head while keeping Whisper and DINOv3 frozen. For each frame, the correspondence head extracts seven entries from $S$ within $\pm 3$ audio steps of the aligned audio step, forming a 7-channel temporal sequence. It then applies two temporal convolutions (kernel size 5, 64 channels), averages across frames, and projects the resulting vector with a linear layer to obtain the correspondence logit $c$. We set $\lambda_{\mathrm{match}}=\lambda_{\mathrm{null}}=1$ and train for 20{,}000 updates with a batch size of 16 clips using Adam and mixed precision. The learning rate warms up linearly to $10^{-4}$ over the first 1{,}000 updates and decays on a cosine schedule to $10^{-6}$.

\vspace{2pt}
\noindent\textbf{Stage~II: data and augmentation.}
The full-frame generalist trains on AVA-ActiveSpeaker, MovieTalk, UniTalk, and WASD, while the face-crop generalist adds Talkies, TalkSet~\citep{tao2021someone}, and Ego4D. Each annotated video is split into consecutive 16-frame chunks so every labeled frame is supervised once per epoch, with each chunk centered inside a 64-frame audio-visual window. Chunks containing a speaker shorter than 8\% of frame height are repeated three times per epoch. For audio augmentation, we mix speech from another video (drawn from a window with at least 75\% speech frames) into 30\% of clips, attenuated by a random gain of 0 to 10\,dB; when a labeled on-screen speaker is active, the distractor sits 5\,dB plus this attenuation below the clip level so the on-screen speaker stays dominant and labels stay valid. No visual augmentation is applied to generalist models in Stage~II.

\vspace{2pt}
\noindent\textbf{Stage~II: losses and optimization.}
Stage~II runs in two phases while keeping DINOv3 and the SAM3 image encoder frozen throughout: a \textit{frozen phase} holding the audio-visual stream fixed, followed by a \textit{fine-tuning phase} that unfreezes it and turns on $\mathcal{L}_{\mathrm{point}}$.

We set the loss weights to $\lambda_{\mathrm{e}}=\lambda_{\mathrm{point}}=1$, $\lambda_{\mathrm{\ell_1}}=\lambda_{\mathrm{asd}}=5$, $\lambda_{\mathrm{GIoU}}=2$, and $\lambda_{\mathrm{aux}}=1$, with unmatched existence negatives weighted by $0.032$; Hungarian matching uses the same $\lambda_{\mathrm{\ell_1}}$, $\lambda_{\mathrm{GIoU}}$, and $\lambda_{\mathrm{e}}$ without a speaking term. Training uses AdamW (weight decay $10^{-4}$, gradient norm clipped at 1, mixed precision, 16 clips per update) with a 500-update linear warmup and cosine decay to $10^{-6}$. The base learning rate is $10^{-4}$ in the frozen phase and $2 \times 10^{-5}$ in the fine-tuning phase, scaled by $0.1$ for pretrained SAM3 layers and by $0.25$ for the fine-tuned audio-visual stream.

Both the full-frame and face-crop models train for one frozen epoch and two fine-tuning epochs. Datasets are mixed proportionally in shuffled batches, except during face-crop fine-tuning, where AVA-ActiveSpeaker and Talkies are repeated three times and WASD twice per epoch. Specialists instead fine-tune the audio-visual stream from the start without $\mathcal{L}_{\mathrm{point}}$ for three epochs.

\vspace{2pt}
\noindent\textbf{Inference.}
At test time, videos are resampled to 25\,fps and split into non-overlapping 16-frame chunks rather than a sliding window, so every frame is predicted once. Each chunk sees a 2.56\,s (64-frame) audio-visual window clipped to the video bounds (or to the face track on face crops) and padded with masked frames when shorter. We run a single forward pass with no test-time augmentation, taking queries with existence score $\ge 0.5$ as detected faces.

\vspace{2pt}
\noindent\textbf{Full-frame evaluation.}
Because ASD benchmarks evaluate every annotated face box whereas OmniSpeak$_{\mathrm{full}}$ predicts its own boxes, in \cref{tab:asd_exp} each annotated face takes the speaking score of the detected face overlapping its box the most on the nearest frame (with no minimum IoU cutoff, since box scales vary across benchmarks). Annotated faces with no overlapping detection (and all faces on frames with no detections) receive a score of $0$, so missed faces penalize mAP and full-frame ASD scores reflect detection errors as well; on AVA-ActiveSpeaker validation, 99.8\% of annotated faces overlap a detection. For ASL (\cref{tab:localization}), we keep detections with existence score $\ge 0.5$ after NMS at IoU 0.3 and match them one-to-one with annotated faces via Hungarian matching on IoU; any speaking face left unmatched at IoU 0.5 (including on frames with no detections) counts as a false negative.

\vspace{2pt}
\noindent\textbf{Face-crop evaluation.}
Face crops require no separate model mode: \omnispeak processes a crop image the same way as a full frame. For specialists and OmniSpeak$_{\mathrm{face}}$, each annotated track is cropped into $224{\times}224$ squares following TalkNet~\citep{tao2021someone}, and the speaking probability is taken from the query matching that face: among the top eight existence queries, we pick the highest-scoring one whose box covers the annotated face center, or fall back to the top-existence query if none does.

\vspace{2pt}
\noindent\textbf{Baseline comparison details.}
In \cref{tab:asd_exp}, Talkies and Columbia baselines include Talkies and TalkSet training data when released. In \cref{tab:avd_main}, AFL-Net also trains on VoxCeleb, and CAVSC provides all published LLR-TV and Bazinga!-gold-TV baseline numbers.

\vspace{2pt}
\noindent\textbf{Diarization.}
For AVD, we keep OmniSpeak$_{\mathrm{full}}$ detections with existence $\ge 0.5$ after NMS at IoU 0.3 and link them at IoU 0.3 (bridging gaps up to 10 frames and dropping tracks $\le 10$ frames). Each track is represented by its mean ArcFace~\citep{deng2019arcface} embedding sampled every fifth frame and grouped via average-linkage agglomerative clustering on cosine distance. A visual identity counts as speaking once one of its faces stays above the speaking threshold for at least three consecutive frames, and an audio cluster requires at least $d_{\min} = 1$\,s overlap to match a visual identity.

Audio diarization uses the released WavLM-Large model from DiariZen~\citep{han2025leveraging}, with voice embeddings extracted by ECAPA-TDNN~\citep{desplanques20_interspeech} over 1.5\,s windows at a 0.75\,s hop. On each benchmark's tuning split (Tab.~\ref{tab:avd_main}), a grid search over the speaking threshold and face clustering distance selects the merging strategy and parameters: \emph{Map} on MSDWild (restricting visual speech to detected speech) and \emph{Relabel} on every other benchmark (with the voice check enabled everywhere except LLR-TV).

On LLR-TV and Bazinga!-gold-TV, whose references cover only transcribed dialogue, we keep only speech within 0.3\,s and 0\,s, respectively, of a Whisper~\citep{radford2023robust} large-v3 word, following CAVSC~\citep{huh2024character} (0.3\,s is our untuned default on LLR-TV, 0\,s is selected on Bazinga!-gold-TV validation). On AVA-AVD, validation favors a voice-first pipeline over DiariZen: each oracle speech window takes the majority visible identity inside it, and remaining windows go to the nearest face-anchored voice prototype or, at low confidence, an off-screen speaker, as in CineSRD~\citep{huang2026cinesrd}.

\subsection{Inference pipeline for multimodal LLMs}
\label{sec:mllm_pipeline}

Tab.~\ref{tab:mllm} compares our model with three general-purpose multimodal LLMs, Gemini~4 Argon, Gemini~4 Carbon and GPT-6.3 Astra; all run as released via their providers' APIs (Google's Gemini API and OpenAI's Responses API) with no fine-tuning or in-context examples.

\begin{figure*}[t]
  \centering
  \fbox{\begin{minipage}{0.97\textwidth}
  \footnotesize\ttfamily\raggedright
  \textrm{\textbf{System prompt}}\par\smallskip
  You label active speakers in movie clips.\par\smallskip
  You are given a run of consecutive frames from one clip with no frame skipped (24 frames per second). Each frame is preceded by its index and its time in seconds. In every frame the candidate faces are outlined with a coloured box and tagged with a number; a number refers to the same person in every frame of the clip. The colour of a box only tells the people apart and says nothing about who is speaking. People without a box are not candidates.\par
  The sound of the clip during these frames is attached as one audio recording. The recording starts at the time of the first frame, so a position in it plus the first frame's time is the clip time. A voice may belong to a numbered person, to a person without a number, or to someone off screen.\par
  For every frame, and for every numbered face in that frame, estimate the probability between 0 and 1 that this person is speaking audibly at that moment: their own voice is producing speech that can be heard. A person who is listening, silent, only reacting, or whose mouth is open without speech is not speaking. Several numbered people can speak at once, and in many frames none of them does. Use the mouth and jaw motion across neighbouring frames, how each voice lines up with the mouth motion, head pose, gaze and the scene.\par\smallskip
  Answer with JSON only: one entry per frame, in order, each with the frame's index and one entry per numbered face listed for that frame, giving the face's number as "id" and the probability as "speaking".\par
  \medskip\hrule\medskip
  \textrm{\textbf{Request} (one window of 26 frames)}\par\smallskip
  Clip window of 26 frames, 0.00 s to 1.08 s. Numbered faces in this window: 1, 2, 3, 4.\par
  Audio recording of the window (starts at t = 0.00 s): \textrm{$\langle$audio$\rangle$}\par
  Frame 0 (t = 0.00 s); numbered faces: 2, 3, 4 \textrm{$\langle$image$\rangle$}\par
  Frame 1 (t = 0.04 s); numbered faces: 2, 3, 4 \textrm{$\langle$image$\rangle$}\par
  \textrm{\ldots}\par
  Frame 25 (t = 1.04 s); numbered faces: 1, 2, 3 \textrm{$\langle$image$\rangle$}\par
  Return the 26 frames in order, indices 0 to 25.
  \end{minipage}}
  \caption{\textbf{Prompt for the multimodal LLMs.}
  Top: the system prompt, identical for every request and model.
  Bottom: the layout of one request; $\langle$audio$\rangle$ and $\langle$image$\rangle$ stand for the attached recording and frames.}
  \label{fig:mllm_prompt}
\end{figure*}

\vspace{2pt}
\noindent\textbf{Data.}
We evaluate on 100 clips from the MovieTalk test set, sampled with a fixed random seed so each of the 46 test movies contributes proportionally to its clip count (with at least one clip per movie). The subset spans 14.3 minutes and contains 65{,}045 face boxes, of which 8{,}979 (13.8\%) are speaking.

\vspace{2pt}
\noindent\textbf{Visual input.}
Each clip is decoded at its native frame rate and downscaled so the longer side is at most 1{,}280 pixels. On every frame, we draw the ground-truth face boxes and label each with a numeric ID. Each face track keeps the same ID and box color across the clip regardless of speaking state (excluding red and green, which are reserved for active-speaker visualizations). The LLMs therefore only classify numbered faces rather than localizing them.

\vspace{2pt}
\noindent\textbf{Requests.}
We split each clip into consecutive windows of at most 40 frames (1.6\,s median), yielding 564 independent requests and 20{,}480 images. Each request attaches the window's audio as one mono 24\,kHz track starting at the first frame, followed by the frames in order, each annotated with its frame index, timestamp in seconds, and visible face IDs. Figure~\ref{fig:mllm_prompt} shows the prompt and request layout. Gemini processes each frame at its default media resolution (1{,}120 tokens) and GPT-6.3 Astra at its original detail (about 1{,}000 tokens on average), giving roughly 41k and 37k input tokens per request.

\vspace{2pt}
\noindent\textbf{Output.}
A JSON schema constrains each response to return one entry per frame with a speaking probability in $[0,1]$ for every numbered face in that frame. All three models run at reasoning level \texttt{high}, the highest setting of the Gemini models; GPT-6.3 Astra also offers \texttt{xhigh} and \texttt{max}, which we did not run. Other API parameters keep their defaults. Including reasoning tokens, Argon, Carbon and Astra average 2.7k, 8.0k and 1.7k output tokens per request.

\vspace{2pt}
\noindent\textbf{Scoring.}
Each ground-truth face box receives the speaking probability predicted for its track on that frame, evaluating all 65{,}045 boxes at the native frame rate (boxes on frames without a speaking label count as non-speaking). We report average precision under the AVA protocol along with precision, recall, and F1 at threshold 0.5. Since the MLLMs return only a small set of discrete probability values (65 distinct values for Argon, 66 for Carbon and 241 for Astra), many boxes tie; we report AP with ties broken optimistically in the model's favor and show, in brackets, the AP when tied boxes are grouped together. Passing ground-truth labels through the same request and answer format reaches 100 on all metrics, verifying our pipeline.

\vspace{2pt}
\noindent\textbf{Unanswered requests.}
Argon returns a valid response for 563 of the 564 requests and Carbon for 562: one request triggers the input safety filter for both Gemini models, and one Carbon request exhausts its 32{,}768-token output limit on reasoning across two attempts. Carbon also leaves out predictions for 1{,}151 faces across 13 responses. GPT-6.3 Astra answers all 564 requests, including the one the Gemini filter blocks, and predicts every face. Any face missing a prediction defaults to probability $0$ during evaluation.

\vspace{2pt}
\noindent\textbf{Cost.}
The cost in Tab.~\ref{tab:mllm} is computed from the input and output token counts each API reports, at list prices: \$4 and \$20 per million input and output tokens for the Gemini models (since 1~December~2026; our runs used introductory prices of \$2 and \$10), and \$8 and \$40 for GPT-6.3 Astra. Reasoning tokens are billed as output tokens.

\vspace{2pt}
\noindent\textbf{Differences from our model.}
The comparison is asymmetric in two ways. First, the MLLMs take ground-truth face boxes, whereas our model in Tab.~\ref{tab:mllm} runs on raw frames and audio and localizes faces itself (giving each ground-truth box the speaking probability of the highest-overlapping detection, or $0$ if none overlaps). Second, our model trains on the MovieTalk training set whereas the MLLMs run zero-shot, and each MLLM request spans only a 1.6\,s window rather than the full clip.

\section{MovieTalk dataset}
\label{sec:supp_movietalk}

\subsection{Annotation tool}
\label{sec:supp_annotation}

\begin{figure}[t]
    \centering
    \includegraphics[width=\linewidth]{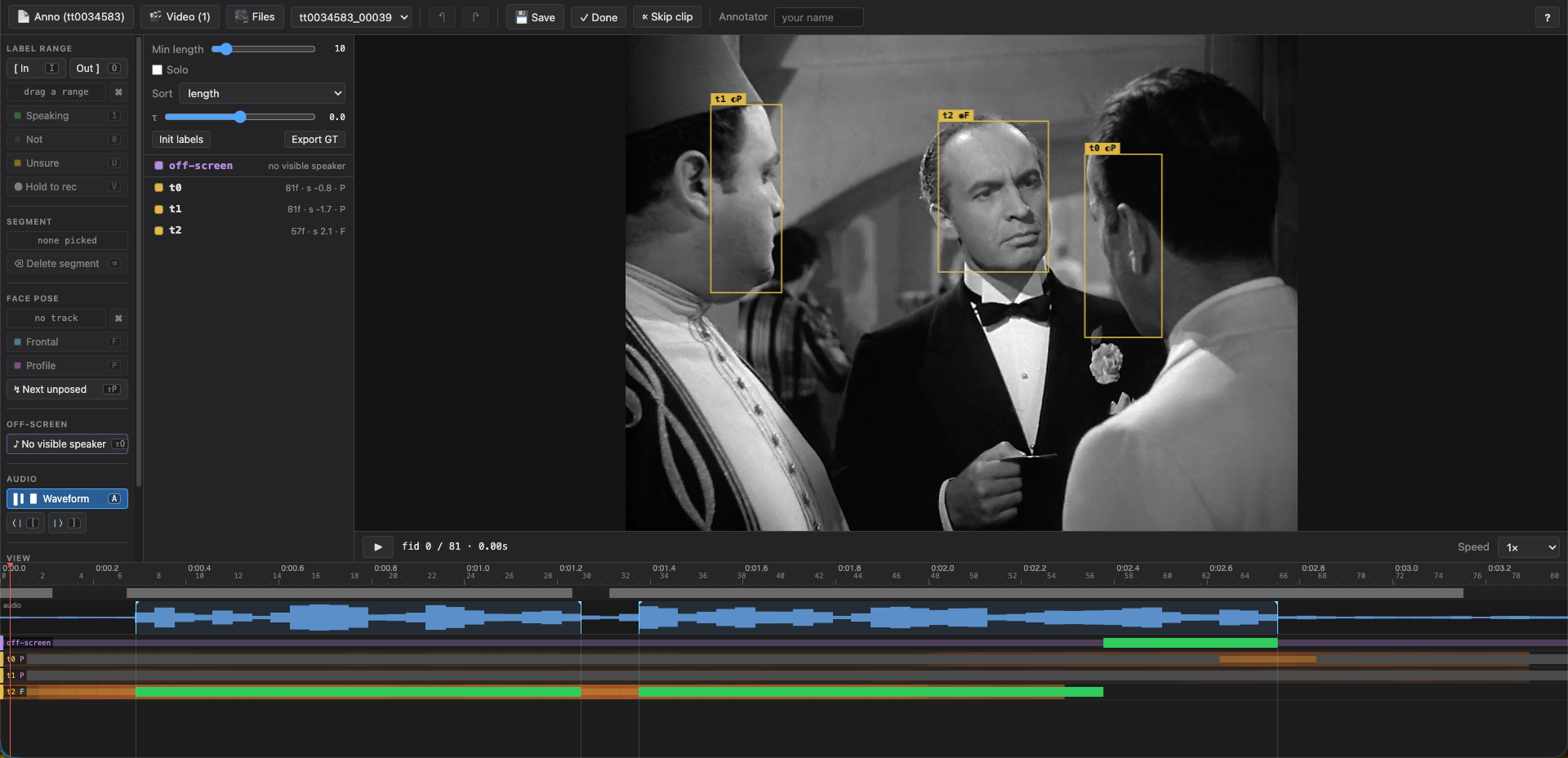}
    \caption{\textbf{Annotation tool for MovieTalk.}
    \textit{Top:} The clip with its face tracks; each box carries the track name and its pose label (F: frontal, P: profile).
    \textit{Bottom:} The audio waveform (blue) and one bar per face track, plus one bar for off-screen speech (purple). Green segments are the speaking labels, and orange shading is the prediction of an earlier model, shown as a reference.}
    \label{fig:annotation_tool}
\end{figure}

We annotate MovieTalk with a web-based tool (Fig.~\ref{fig:annotation_tool}) that shows each clip alongside its face tracks above a timeline containing one bar per track plus an extra bar for off-screen speech. Clicking a face highlights its timeline bar.

\vspace{2pt}
\noindent\textbf{Task.}
For each face track, the annotator marks all frames where that person speaks and assigns a pose label (frontal or profile) based on the dominant orientation while talking.

\vspace{2pt}
\noindent\textbf{Editing.}
Speaking intervals are edited directly along each track's bar: annotators drag across a time range to add a segment, drag its edges to refine start or end boundaries, and delete segments with a key press. Two visual aids guide boundary placement: the audio waveform and overlaid predictions from an earlier model. Both serve only as references; annotators are instructed to label strictly what they hear.

\vspace{2pt}
\noindent\textbf{Special cases.}
When an on-scene speaker has no visible face box (for example, facing away from the camera), their speech is still recorded on that person's track bar, whereas off-screen speech goes on the off-screen bar. Clips with poor face tracks are flagged and left unlabeled.

\vspace{2pt}
\noindent\textbf{Quality control.}
In the training split, each clip is labeled by a single annotator. For the test split, two annotators label each clip independently; whenever their annotations disagree, the second annotator is notified of the discrepancies and chooses which version to keep. On average, one annotator spends roughly three minutes per minute of film.

\subsection{More examples from the dataset}
\label{sec:supp_annotation_examples}

\begin{figure*}[t]
    \centering
    \includegraphics[width=\linewidth]{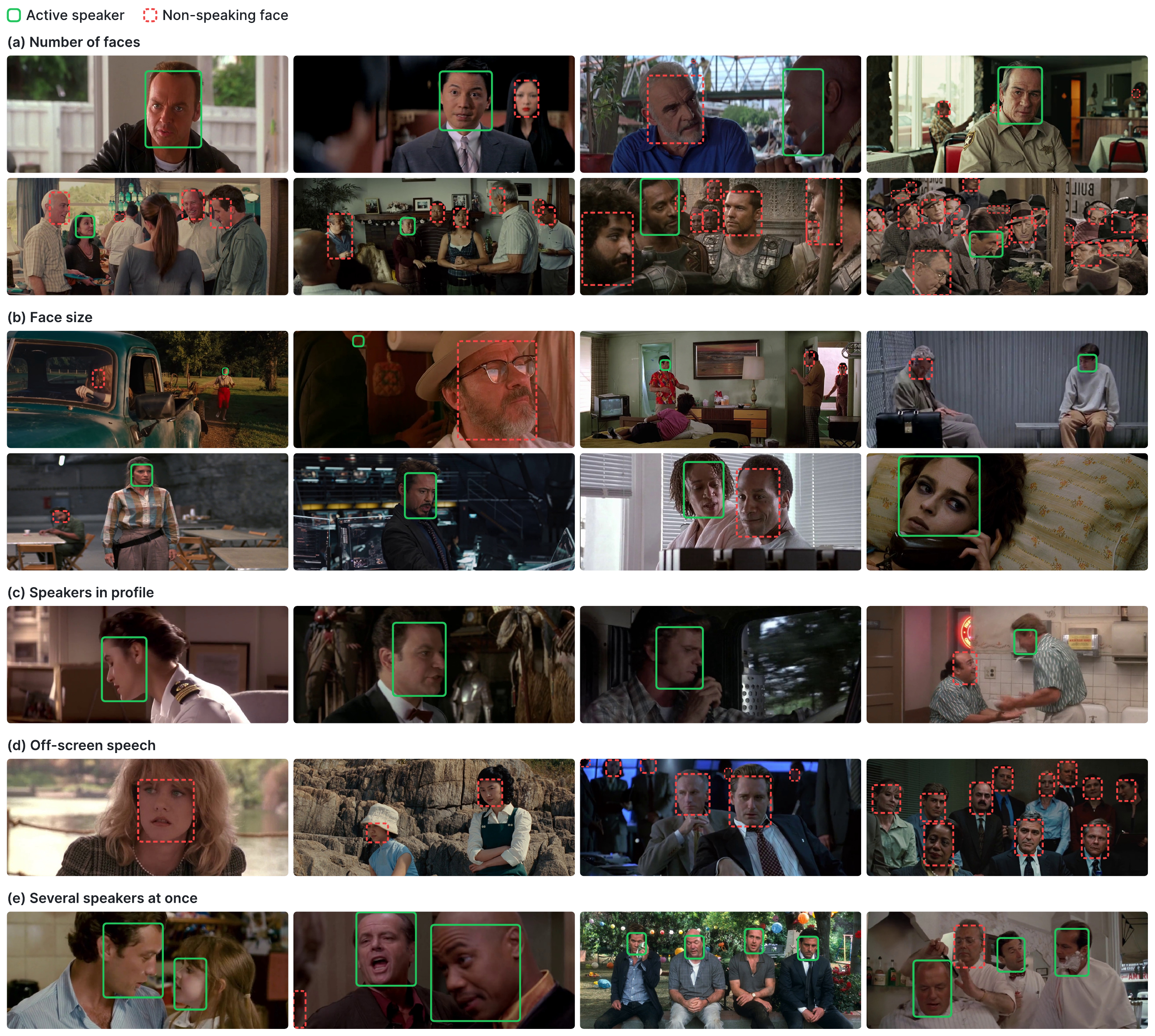}
    \caption{\textbf{More examples from MovieTalk.}
    Annotated frames grouped by case.
    \textit{(a)}~Number of faces, from a single face to crowds.
    \textit{(b)}~Face size, from small faces in wide shots to close-ups.
    \textit{(c)}~Speakers in profile.
    \textit{(d)}~Off-screen speech: the voice comes from off screen, so every visible face is labeled non-speaking and the frame carries the off-screen speech label.
    \textit{(e)}~Several people speaking at once.}
    \label{fig:supp_movietalk_examples}
\end{figure*}

Figure~\ref{fig:supp_movietalk_examples} shows more annotated frames from MovieTalk across five challenging scenarios: crowded shots, small faces, profile speakers, off-screen speech, and simultaneous speakers.

\vspace{2pt}
\noindent\textbf{Number of faces.}
Scenes span single-person shots to dense crowds (Fig.~\ref{fig:supp_movietalk_examples}\,(a)), with every visible face annotated, including background individuals. MovieTalk averages 3.20 faces per frame, compared to 1.46--2.61 in AVA-ActiveSpeaker, UniTalk, and WASD (\cref{tab:dataset_stats}). More faces per frame bring far more silent listeners: in the last crowd example, one downward-looking speaker is surrounded by over fifteen silent faces.

\vspace{2pt}
\noindent\textbf{Face size.}
Face sizes range from a few pixels across in wide shots to close-ups filling much of the frame (Fig.~\ref{fig:supp_movietalk_examples}\,(b)). In MovieTalk, 38.6\% of face boxes cover less than 0.5\% of the frame area, versus 6.6\% in AVA-ActiveSpeaker and 5.1\% in WASD, while the median face covers just 0.9\% (compared to 5.1\% and 2.1\%, respectively). The active speaker is also not always the largest face: in the second example, a small speaking face near the top of the frame appears alongside a silent foreground close-up.

\vspace{2pt}
\noindent\textbf{Speakers in profile.}
In profile views, only one side of the mouth is visible (Fig.~\ref{fig:supp_movietalk_examples}\,(c)). Across MovieTalk, 37.3\% of faces (and 45.2\% in the test split) appear in profile, and every speaking track carries a frontal or profile pose label (Sec.~\ref{sec:supp_annotation}). Sec.~\ref{sec:supp_qualitative} shows that \omnispeak relies more on cues beyond the mouth for profile speakers.

\vspace{2pt}
\noindent\textbf{Off-screen speech.}
When speech comes from off screen (Fig.~\ref{fig:supp_movietalk_examples}\,(d)), every visible face is marked non-speaking (even while moving or reacting), and the frame carries an off-screen speech label. An on-scene speaker without a visible face box (for example, turned away from the camera) is not treated as off-screen; their speech stays on that person's track (Sec.~\ref{sec:supp_annotation}). Off-screen speech makes up 23.6\% of all speaking activity in MovieTalk (12.2\% of total video duration) and is annotated frame by frame, whereas Talkies, the only prior benchmark with off-screen annotations, gives one label per 1.5\,s clip. These cases test directly whether a model associates speech with a visible face only when that face produces it (Sec.~\ref{sec:supp_abl_infonce}).

\vspace{2pt}
\noindent\textbf{Several speakers at once.}
Because speaking labels are annotated independently per track, several faces can be marked speaking on the same frame during overlapping dialogue or group speech (Fig.~\ref{fig:supp_movietalk_examples}\,(e)). Models must therefore evaluate each face on its own rather than picking one active speaker per frame.

\section{Qualitative examples}
\label{sec:supp_qual_examples}

\begin{figure*}[t]
    \centering
    \includegraphics[width=\linewidth]{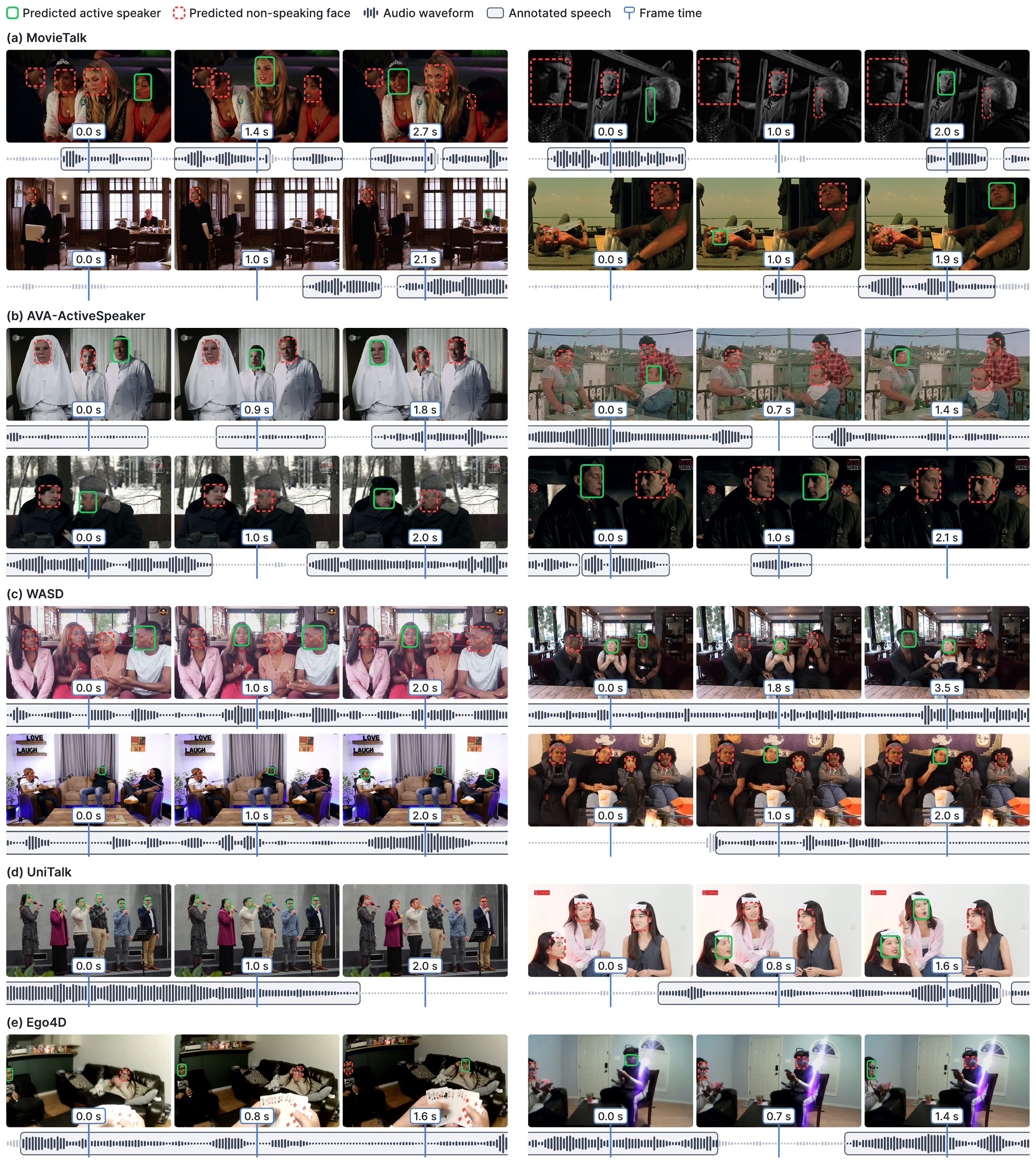}
    \caption{\textbf{Additional qualitative results of \omnispeak{}.}
    Four clips each from MovieTalk, AVA-ActiveSpeaker, and WASD, and two each from UniTalk and Ego4D.
    The model detects faces across three frames per clip and predicts their speaking states.
    The waveform beneath each clip shows the audio track, with annotated speech segments outlined and markers indicating where each frame falls. 
    }
    \label{fig:supp_qual_examples}
\end{figure*}

Figure~\ref{fig:supp_qual_examples} extends Fig.~\ref{fig:qualitative} from three movie clips to sixteen clips across five benchmarks: MovieTalk, AVA-ActiveSpeaker, WASD, UniTalk, and Ego4D. On each clip, \omnispeak{} detects faces directly from full frames and scores whether each face is speaking, shown beside the audio waveform and annotated speech intervals.

\vspace{2pt}
\noindent\textbf{MovieTalk.}
In the first clip (Fig.~\ref{fig:supp_qual_examples}\,(a)), \omnispeak{} tracks four women taking turns speaking in a dimly lit room. In the second, black-and-white clip, it detects the opening speaker even while turned away with only the edge of his face visible, stays silent during the pause, and then marks the young man behind bars as speaking. In the third, wide-angle shot, everyone stays silent before speech begins, after which the small face of the man seated at the back desk is marked active. In the fourth, after a silent first frame, speaking passes from the man lying on his back (whose eyes are hidden by sunglasses) to the man sitting beside him.

\vspace{2pt}
\noindent\textbf{AVA-ActiveSpeaker.}
These four clips show turn-taking among two or three people (Fig.~\ref{fig:supp_qual_examples}\,(b)). In the first clip, speaking shifts from the man to the woman next to him and then to the nun. In the remaining three clips, turns are broken by pauses with no false positives during silence, and small background faces near the edges of the last clip are still detected as non-speaking.

\vspace{2pt}
\noindent\textbf{WASD.}
These clips cover lively group conversations with heavy overlapping speech (Fig.~\ref{fig:supp_qual_examples}\,(c)). Two simultaneous speakers are marked active in the middle frame of the first clip and in two frames of the second, and all three people are detected as speaking in the final frame of the third clip. In the fourth clip, no face is active before speech starts, and \omnispeak{} keeps tracking the speaker even as she turns her head and raises a hand to her face.

\vspace{2pt}
\noindent\textbf{UniTalk.}
In the first clip, all six people holding microphones are detected as speaking throughout the annotated speech interval and switch back to non-speaking once it ends (Fig.~\ref{fig:supp_qual_examples}\,(d)). In the second clip, no face is marked active before speech starts; the woman on the left edge speaks first, and by the final frame both she and the woman standing in the middle are predicted as speaking.

\vspace{2pt}
\noindent\textbf{Ego4D.}
Recorded from a head-mounted camera, these clips reflect the wearer's head motion and often clip faces at the frame boundaries (Fig.~\ref{fig:supp_qual_examples}\,(e)). During a card game in the first clip, speaking shifts from the person on the left edge to the woman on the sofa while the wearer's hands hold the cards. In the second clip, \omnispeak{} marks the person seated in the middle first, predicts no active faces during the pause, and then picks up the person on the left edge.

\end{document}